\documentclass[11pt,a4paper,logo]{googledeepmind}

\setleftlogo[180pt]{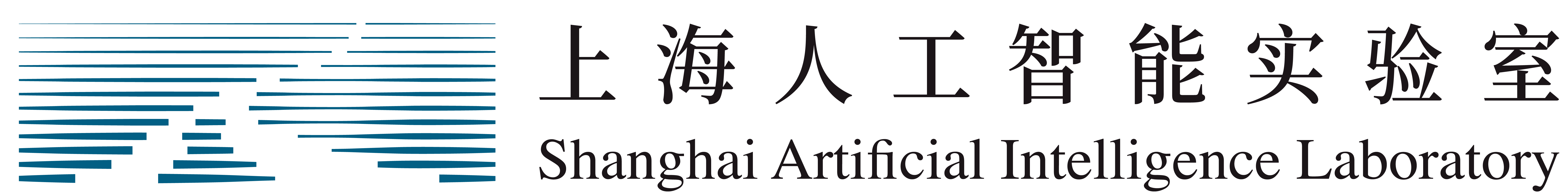}
\setrightlogo[20pt]{}

\usepackage[T1]{fontenc}
\usepackage{pifont}
\usepackage[
    natbib=true,
    backend=biber,
    style=numeric,
    sorting=none
]{biblatex}
\AtEveryBibitem{\clearfield{month}}
\AtEveryBibitem{\clearfield{day}}
\usepackage{csquotes}

\newcommand{\ModelName}{Sumeru-4B}

\title{\ModelName: Pushing the Frontier of Scientific Reasoning at 4B Scale}

\author{
    \protect\makebox[\linewidth][l]{%
        \protect\makebox[\dimexpr\linewidth+23pt\relax][s]{%
            Shengji~Tang\textsuperscript{*}, Haonan~He\textsuperscript{*}, Yichen~Jiang,
            Weihao~Lin, Fangchen~Yu, Wenlong~Zhang, Shufei Zhang, \ignorespaces
        }%
    }\protect\newline
    Wanli Ouyang, Bo Zhang, Peng Ye\textsuperscript{\textdagger}\\
    AI4SGI Team, Shanghai AI Laboratory\quad
    \textsuperscript{*} Equal contribution\quad \textsuperscript{\textdagger} Project lead and corresponding author
}

\usepackage{pdflscape}

\usepackage{textcomp}
\usepackage{rotating}

\usepackage{setspace}
\usepackage{microtype}
\ifdefined\XeTeXversion
    \microtypesetup{tracking=false}
\fi

\usepackage{graphicx}
\usepackage{fontawesome5}
\usepackage{subcaption}
\usepackage{caption}
\usepackage{wrapfig}

\usepackage{booktabs}
\usepackage[table]{xcolor}

\usepackage{array}
\usepackage{threeparttable}
\usepackage{multirow}

\usepackage{amsmath}
\usepackage{siunitx}

\usepackage{enumitem}
\usepackage{float}
\usepackage{longtable}
\usepackage{seqsplit}
\usepackage{framed}

\usepackage{tikz}
\usetikzlibrary{arrows.meta,positioning,fit,calc}

\usepackage{ragged2e}
\usepackage[most]{tcolorbox}

\usepackage{makecell}
\usepackage{tabularray}

\usepackage[symbol]{footmisc}
\newcolumntype{Y}{>{\RaggedRight\arraybackslash}X}

\usepackage{hyperref}
\hypersetup{
    pdftitle={Sumeru-4B: Pushing the Frontier of Scientific Reasoning at 4B Scale},
    pdfauthor={Shengji Tang, Haonan He, Yichen Jiang, Weihao Lin, Fangchen Yu, Wenlong Zhang, Shufei Zhang, Wanli Ouyang, Bo Zhang, Peng Ye},
    colorlinks=true,
    linkcolor=blue,
    citecolor=blue,
    filecolor=black,
    urlcolor=blue
}

\tcbuselibrary{skins, breakable}
\usepackage{bm}

\usepackage{tocloft}

\usepackage{etoolbox}
\usepackage{arydshln}
\makeatletter
\patchcmd{\@tocline}
    {\hfil}
    {\leaders\hbox{\hfil}\hfil}
    {}{}
\makeatother

\newcommand{\SumeruHomepageURL}{https://ai4sgi.github.io/Sumeru}
\newcommand{\SumeruHuggingFaceURL}{https://huggingface.co/AI4SGI/Sumeru}
\newcommand{\SumeruGitHubURL}{https://github.com/AI4SGI/Sumeru}
\newcommand{\SumeruModelScopeURL}{https://modelscope.cn/models/AI4SGI/Sumeru}

\newcommand{\SumeruCoverLink}[3]{%
    \ifdefempty{#1}{\mbox{#2\enspace#3}}{\href{#1}{\mbox{#2\enspace#3}}}%
}
\newcommand{\SumeruCoverIcon}[1]{%
    \raisebox{-.16em}{\includegraphics[height=1.04em]{figure/cover_icons/#1.png}}%
}

\newcommand{\SumeruCoverLinks}{%
    \par\vspace{3pt}%
    \begingroup
    \centering\normalfont\bfseries\fontsize{10}{12}\selectfont
    \SumeruCoverLink{\SumeruHomepageURL}{\textcolor[HTML]{0598D5}{\faGlobe}}{Homepage}%
    \hspace{1.7em}%
    \SumeruCoverLink{\SumeruHuggingFaceURL}{\SumeruCoverIcon{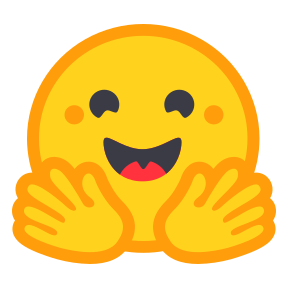}}{Hugging Face}%
    \hspace{1.7em}%
    \SumeruCoverLink{\SumeruGitHubURL}{\textcolor[HTML]{24292F}{\faGithub}}{GitHub}%
    \hspace{1.7em}%
    \SumeruCoverLink{\SumeruModelScopeURL}{\SumeruCoverIcon{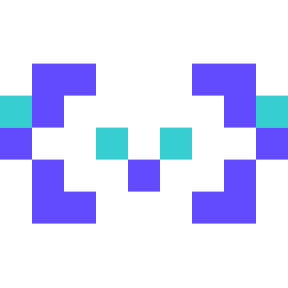}}{ModelScope}%
    \par
    \endgroup
}

\begin{abstract}

Frontier scientific reasoning in large language models (LLMs) remains concentrated in models with more than ten billion parameters, while compact models struggle with long-chain deduction and cross-disciplinary problem solving. Standard post-training pipelines that combine supervised fine-tuning (SFT), domain-specific reinforcement learning (RL), and multi-teacher on-policy distillation (MOPD) face two obstacles when scaled down to compact LLMs: 1) enhancing complex reasoning capability with SFT sharply concentrates the output distribution and limits subsequent RL exploration; 2) MOPD with domain-specialized teachers harms other disciplines. Considering these bottlenecks, we present \textbf{\ModelName}, a 4B model trained to push the upper bound of compact scientific reasoning. We obtain the proof-SFT model by fine-tuning on mathematical proofs. Instead of starting RL from this low-entropy model, we freeze it as a teacher and redistill it into the base model through entropy-regularized on-policy distillation (ER-OPD). ER-OPD regularizes the student's top-$k$-plus-tail entropy and transfers rigorous deductive behaviors while retaining predictive uncertainty for downstream exploration. From the shared initialization, we specialize mathematics, physics, chemistry-biology, and scientific-coding teachers at the 4B scale using domain-specific RL, which leaves all disciplines with a common architecture and vocabulary. When consolidating these teachers with MOPD, we pair each teacher with prompts matched to its empirical strengths to combine their complementary expertise while limiting the transfer of off-domain weaknesses. Experiments across eight scientific benchmarks show that the proposed \ModelName{} outperforms all evaluated compact baselines with similar scale, raising FrontierScience-Olympiad accuracy from 42.0\% to 59.0\%, IMO-ProofBench from 20.4 to 44.4, and SciCode from 11.6 to 32.51 over Qwen3.5-4B. Evaluation across six broader reasoning benchmarks further demonstrates the superior general reasoning capability of \ModelName. By compacting reasoning ability across scientific disciplines in a single 4B model, we hope \ModelName{} can bring advanced scientific reasoning closer to on-device deployment and open new possibilities for AI-assisted scientific discovery.
\end{abstract}

\begin{document}
\sloppy

\definecolor{AbstractBgColor}{HTML}{F4F7FB}
\begingroup
\renewcommand{\absfont}{\bfseries\linespread{1}\fontsize{9}{10}\selectfont}
\patchcmd{\maketitle}{\vskip11pt}{\vskip8pt}{}{}
\patchcmd{\maketitle}{\vskip20pt}{\vskip8pt}{}{}
\begin{tcolorbox}[
    colback=AbstractBgColor,
    colframe=AbstractBgColor,
    arc=5pt,
    auto outer arc,
    boxrule=0pt,
    left=8pt, right=8pt,
    top=4pt, bottom=8pt,
    parbox=false,
    width=\textwidth,
    before skip=-800pt,
    after skip=0pt,
    enlarge top by=-12pt
]

 \maketitle
\vspace{-2mm}
\par\smallskip
\begingroup
\centering\fontsize{8.5}{10}\selectfont\itshape
``Mount Sumeru, in all its height and vastness, fits into a mustard seed --- with nothing added and nothing lost.''\\
{\upshape --- The Vimalakirti Sutra}\par
\endgroup
\SumeruCoverLinks

\end{tcolorbox}
\endgroup
\enlargethispage{12pt}
\begingroup
\setlength{\intextsep}{4pt}
\begin{figure}[H]
    \centering
    \includegraphics[width=0.98\textwidth]{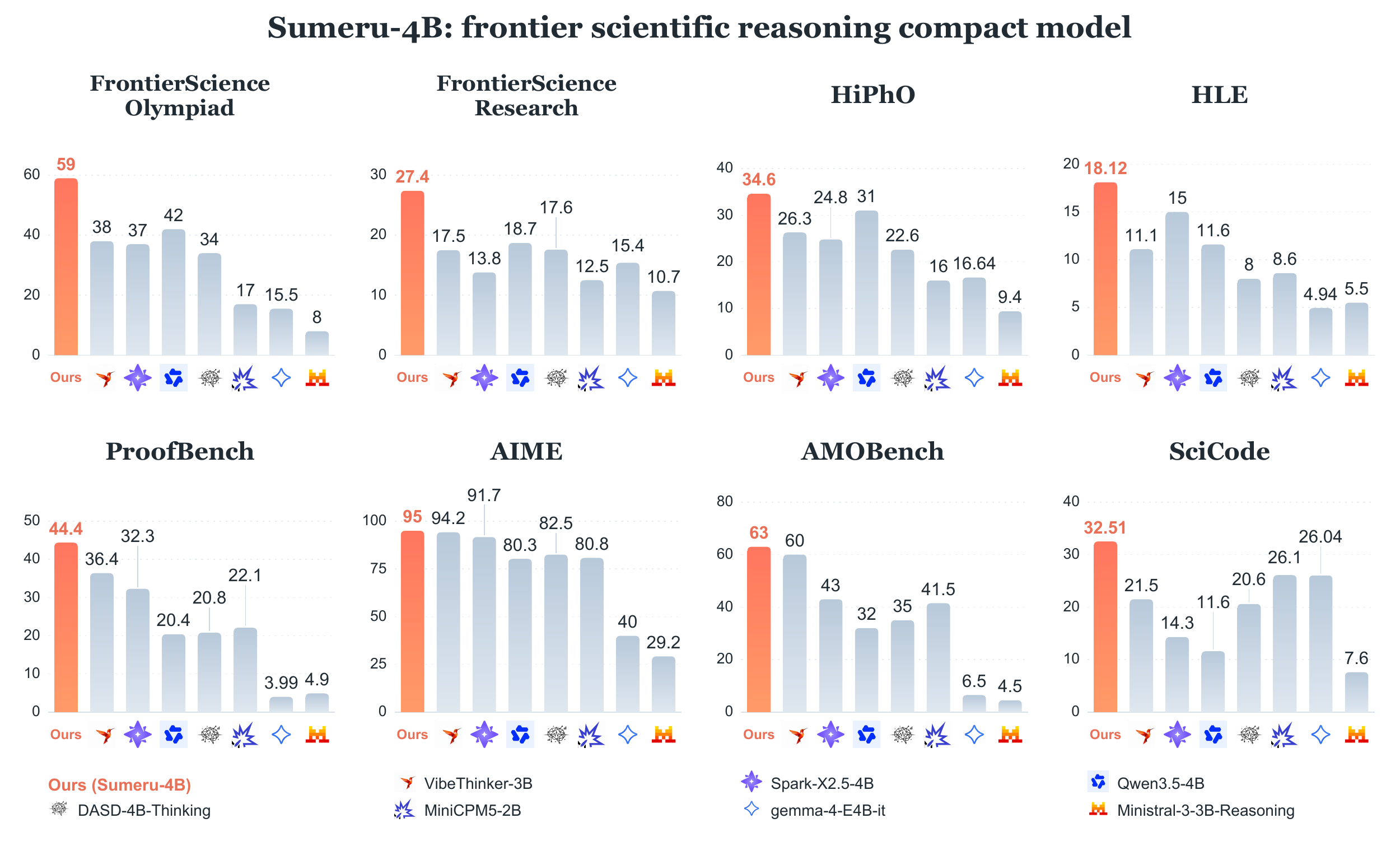}
    \captionsetup{font=footnotesize,skip=4pt}
    \caption{Scientific reasoning performance of \ModelName{} against compact baselines. AIME denotes the 2025 evaluation.}
    \label{fig:performance-comparison}
\end{figure}
\endgroup

\clearpage

\setcounter{tocdepth}{3}
\begingroup
\setlength{\cftbeforesecskip}{3pt}
\setlength{\cftbeforesubsecskip}{0pt}
\tableofcontents
\endgroup
\enlargethispage{1cm}
\thispagestyle{empty}

\newpage
\section{Introduction}
\label{sec:introduction}
Since the emergence of large reasoning models~\cite{jaech2024openai,guo2025deepseek-r1}, language models have moved beyond gold-medal performance at mathematics and physics olympiads~\cite{chen2025p1,li2026achievingsu01} and begun to solve open research problems in mathematics and theoretical physics~\cite{feng2026aletheia,tsoukalas2026formal,brenner2026cosmic}. These capabilities remain concentrated in large models, including P1~\cite{chen2025p1}, P1-VL~\cite{luo2026p1vl}, Intern-S1-Pro~\cite{zou2026intern}, Agents-A1~\cite{bai2026scaling} and Sage-A1.5~\cite{lou2026sage}. Beyond competitions, scientific reasoning underlies the growing use of language models in scientific research~\cite{boiko2023autonomous,lu2024ai,gottweis2026accelerating}. In scientific research workflows, LLMs are called repeatedly to check derivations, verify computations, or debug scientific code, requiring low latency and per-call cost. These inference requirements favor compact models with low parameters. Meanwhile, compact models can also drive local deployment practical when compute is limited or unpublished data cannot be sent to external services. However, current compact models still struggle with scientific problems that require cross-disciplinary knowledge and long chains of reasoning. For example, Qwen3.5-4B~\cite{qwen3.5} solves fewer than half of the problems on FrontierScience-Olympiad~\cite{wang2026frontierscience}, with an accuracy of 42.0\%. Neither VibeThinker-3B~\cite{vibethinker3b2026} nor DASD-4B-Thinking~\cite{dasd2026} reaches 40\% accuracy on the same benchmark, scoring 38.0\% and 34.0\%, respectively. The post-training pipelines used in strong multi-domain reasoning LLMs follow a specialize-then-consolidate recipe: supervised fine-tuning (SFT) establishes a reasoning prior, domain-specific reinforcement learning (RL) develops specialists, and on-policy distillation (OPD) consolidates their expertise in a single student~\cite{guo2025deepseek-r1,yang2025qwen3,li2026achievingsu01,ma2026mopd}. This pipeline was evaluated for large models rather than tailored to the tighter capacity constraints of compact models. This gap raises a practical question: how can we adapt the post-training recipe for large reasoning models to build a single 4B model that reasons effectively across scientific disciplines?

There are two challenges. The first is to establish a strong reasoning prior while preserving the exploration space for domain-specific RL. SFT on curated reasoning trajectories quickly establishes strong reasoning behaviors, but it tends to imitate rather than generalize~\cite{chu2025sft} and concentrates the predictive distribution on few token candidates. Since RL mainly sharpens solutions that the policy already samples~\cite{yue2025doesrl} and is further limited by sampling diversity~\cite{cui2025entropy}, such a model offers little exploration space for subsequent RL. The second challenge is to integrate the specialized teachers with different domains and reasoning styles into a single model whose limited capacity leaves constrained space for conflicting training signals.
We address both challenges with \ModelName{}, which is built on Qwen3.5-4B through a normalize-then-consolidate recipe (Figure~\ref{fig:dem-framework}). The name alludes to the Vimalakirti Sutra, in which Mount Sumeru, the central mountain of Buddhist cosmology, is placed inside a mustard seed without enlarging the seed or shrinking the mountain. This image expresses our aim of fitting as much scientific reasoning as possible into a model of only 4B parameters.

For the first challenge, we train Qwen3.5-4B extensively on approximately 10K cleaned mathematical proofs to obtain the proof-SFT model. Continued fitting strengthens the proof prior and concentrates the predictive distribution, while scientific benchmark performance plateaus (Section~\ref{sec:foundation}). To retain a broader exploration space for subsequent RL, we freeze this model as a teacher and redistill it into the base model through entropy-regularized OPD. This objective applies a clipped policy loss to the student's top-$k$ tokens and a tail bucket, with the log-probability ratio between teacher and student in each bucket as a dense advantage, and regularizes the entropy of the same top-$k$-plus-tail distribution with coefficient $\beta$. At a fixed prefix and support, the exact regularized reverse KL is minimized by the teacher distribution at temperature $1+\beta$, preserving the teacher's ranking of continuations. Unlike teacher softening, ER-OPD adapts the entropy gradient to the current student at every update (Section~\ref{sec:entropy-opd}). From this extensible initialization, we train four specialist teachers through domain-specific RL. Physics RL yields both the physics and mathematics teachers. The mathematics teacher, trained for more steps, reasons substantially longer and holds a clear advantage on mathematical tasks, whereas the physics teacher, trained for fewer steps, reaches comparable physics accuracy with more concise reasoning. For chemistry and biology, whose open-ended answers resist exact matching, rubric-based RL~\cite{gunjal2025rubrics} yields a joint teacher, and RL on scientific coding tasks yields a scientific coding teacher.

For the second challenge, we consolidate the teachers through multi-teacher on-policy distillation (MOPD)~\cite{ma2026mopd} with teacher-advantage data. The teachers and student share a 4B architecture and tokenizer, enabling direct comparison of token distributions while avoiding the capacity gap in distillation from larger models~\cite{mirzadeh2020improved,tang2024boosting,tang2024enhanced,lin2024s2hpruner}.
A prompt's domain alone can be a poor predictor of which teacher will solve it. For example, we found 77 physics questions on which only the chemistry and biology teacher succeeded in at least 8 of 16 attempts (Section~\ref{sec:expert-complementarity}). To construct teacher-advantage data, we collect multiple rollouts from each candidate teacher on the same prompts. We grade these rollouts using the grading criteria for each task and use the empirical success rates to pair prompts offline with the teachers that solve them most reliably. During MOPD, the assigned teacher provides token-level feedback on the student's own rollout~\cite{agarwal2024onpolicy,gu2024minillm}. The resulting dense 4B model requires neither routing nor teacher calls at inference.

Figure~\ref{fig:performance-comparison} and Table~\ref{tab:performance-comparison} show that \ModelName{} outperforms all evaluated compact LLMs of up to 4B parameters on eight benchmarks spanning scientific reasoning, mathematics, and scientific coding. Compared with the base model Qwen3.5-4B, \ModelName{} raises FrontierScience-Olympiad accuracy from 42.0\% to 59.0\% and the SciCode score from 11.60 to 32.51. It remains competitive with models in the 8B–40B range, surpassing Qwen3.5-35B-A3B on FrontierScience-Research by +0.6. Moreover, the gains extend beyond scientific reasoning. \ModelName{} achieves the highest score among the evaluated compact models on all six broader reasoning benchmarks, improving over its base model by +17.19 on ZebraLogic and +13.86 on BBEH Mini. Meanwhile, we further examine how to broaden the predictive distribution while retaining its reasoning ability. In the proof-prior transfer experiments, ER-OPD achieves both the highest mean evaluation score and entropy compared with existing OPD methods. More analysis experiments across the SFT, OPD, and RL demonstrate that OPD is the only stage where stronger entropy regularization increases training entropy and improves reasoning ability. Finally, the MOPD comparisons verify that matching training prompts to each teacher’s strengths yields larger gains than switching distillation objectives. We envision \ModelName{} as a step toward local assistants that researchers can use throughout a scientific investigation. A single compact model could help a researcher formulate a physical hypothesis, derive its mathematical consequences, and implement a simulation without switching between domain specialists. Local deployment would allow researchers to consult the model repeatedly while keeping unpublished data and code on their own hardware. Our longer-term goal is to make local AI assistance practical for research teams with limited computing resources and to shorten the path from an idea to a verifiable scientific achievement.
\looseness=-1

Our main contributions are as follows.
\begin{itemize}[leftmargin=1.5em,itemsep=2pt,topsep=3pt,label=\raisebox{0.22ex}{\rule{0.55em}{0.55em}}]
    \item We introduce a normalize-then-consolidate framework for scientific reasoning across mathematics, physics, chemistry, biology, and scientific coding. We show that 1)~ER-OPD improves both student entropy and mean reasoning accuracy over Standard OPD at 4B and 35B, 2)~a single physics RL run yields distinct physics and mathematics specialists, and 3)~matching prompts to teacher strengths yields larger gains than changing the MOPD objective.
    \item We develop \ModelName{}, a dense 4B model that combines the expertise of five teachers without routing at inference. The same model matches the physics teacher on FrontierScience-Olympiad and surpasses the coding teacher on SciCode. Two techniques enable this result: 1)~ER-OPD to preserve exploration while transferring a mathematical proof prior and 2)~MOPD on teacher-advantage data to consolidate complementary expertise.
    \item \ModelName{} outperforms all nine compact baselines on eight scientific and six broader reasoning benchmarks. It surpasses Qwen3.5-9B on all eight scientific benchmarks and ranks first on AMO-Bench with $63.00$, ahead of VibeThinker-3B at $60.00$.
\end{itemize}

\section{Related Work}
\label{sec:related-work}

\begingroup
\titlespacing*{\paragraph}{0pt}{1.5ex plus1pt minus1pt}{1em}
\paragraph{Compact models for scientific reasoning.}
P1 and P1-VL study physics olympiad problems in text and multimodal settings~\cite{chen2025p1,luo2026p1vl}, while SU-01 and Intern-S1-Pro extend scientific reasoning across disciplines~\cite{li2026achievingsu01,zou2026intern}.
Agents-A1~\cite{bai2026scaling} distills expertise from six domains, while Sage-A1.5~\cite{lou2026sage} coordinates subagents and verifies intermediate results during scientific exploration.
At smaller scales, general-purpose models such as Qwen3.5-4B, MiniCPM5-2B, Spark-X2.5-4B, and Ministral-3~\cite{qwen3.5,minicpm5_2026,sparkx25_2026,ministral3_2026} provide a starting point for local deployment. Recent compact reasoners differ in how they acquire extended reasoning skills. DeepSeek-R1-Distill trains smaller models on solutions generated by a larger reasoner~\cite{guo2025deepseek-r1}. DASD-4B-Thinking improves the distributional alignment of sequence-level distillation~\cite{dasd2026}, while VibeThinker-3B combines curriculum SFT, multi-domain RL, and offline self-distillation~\cite{vibethinker3b2026}. DRIFT-8B-Physics specializes in physics~\cite{drift2026}. Scientific reasoning often spans several of these skills within a single problem. For example, a numerical simulation requires both deriving the governing equations and translating them into executable code. We evaluate the same 4B model on tasks ranging from solving olympiad problems and constructing proofs~\cite{yu2025hiphofarmllmshumans,luong2025robustmathematicalreasoning} to answering research questions and implementing scientific algorithms~\cite{wang2026frontierscience,2026hle,tian2024scicoderesearchcodingbenchmark}.

\paragraph{Reasoning priors and domain specialization.}
SFT on carefully selected reasoning traces can elicit long derivations even with a small training set~\cite{abdin2025phi4reasoning,muennighoff2025s1}. Subsequent RL can improve generalization beyond the demonstrations~\cite{chu2025sft}. Verifiable rewards can be obtained by checking final answers~\cite{jaech2024openai,guo2025deepseek-r1,shao2024deepseekmath,zheng2025gspo} or running unit tests on scientific code, as in SciWalker~\cite{li2026sciwalker}. Rubrics provide partial credit for open-ended explanations~\cite{gunjal2025rubrics}. Both approaches depend on the solutions that the initial policy can sample~\cite{yue2025doesrl}. Prior work addresses declining entropy during RL through asymmetric clipping~\cite{yu2025dapo} or selective constraints on token updates~\cite{cui2025entropy}. Our proof-SFT experiments identify an earlier loss of diversity. Token entropy continues to fall after scientific reasoning scores stabilize. We retain this model as a proof teacher and regulate the student's entropy before domain RL begins.

\paragraph{On-policy distillation and predictive entropy.}
Knowledge distillation transfers a teacher's predictive distribution to a student~\cite{hinton2015distilling}. A large capacity gap can limit this transfer~\cite{mirzadeh2020improved}. Qwen3 combines off-policy and on-policy distillation from larger models~\cite{yang2025qwen3}. In the on-policy setting, the teacher scores continuations at prefixes generated by the student~\cite{agarwal2024onpolicy,gu2024minillm}. Recent methods differ in how they use this feedback. GOPD rescales the teacher reward relative to the KL penalty~\cite{yang2026gopd}, and EOPD adds forward-KL supervision where the teacher has high entropy~\cite{jin2026eopd}. ER-OPD instead regularizes the student's own entropy throughout proof transfer. We also compare ER-OPD with raising the teacher temperature. The two methods share the same optimum at a fixed prefix, yet their updates differ when rollout advantages are frozen. ER-OPD recomputes the entropy gradient as the student changes during optimization.

\paragraph{Combining expertise across domains.}
Nemotron-Cascade trains one policy sequentially across domains~\cite{wang2025nemotroncascade}. Nemotron-Cascade 2 distills from strong intermediate checkpoints to recover capabilities lost during later stages~\cite{yang2026nemotroncascade2}. When specialists train independently, routing retains multiple models at inference~\cite{tang2026beyond}, whereas parameter merging~\cite{wortsman2022soups,ilharco2023taskarithmetic,yadav2023ties} and output fusion~\cite{wan2024fusellm} combine their knowledge in one model. MOPD assigns a teacher to each prompt and distills its predictions on student rollouts~\cite{ma2026mopd}. Prior work on instruction tuning selects examples by quality or relevance to a target task~\cite{2024alpagasus,2024less}. In MOPD, the value of a prompt also depends on which teacher supplies the feedback. We train specialists from a common 4B policy and use their measured strengths to construct teacher-prompt pairs. We compare two objectives on the same manually assigned prompts, then evaluate teacher-advantage data under each objective. Only the student is needed at inference.
\par\endgroup

\section{Training Pipeline}
\label{sec:method}

\begin{figure}[!htbp]
    \centering
    \includegraphics[width=\textwidth]{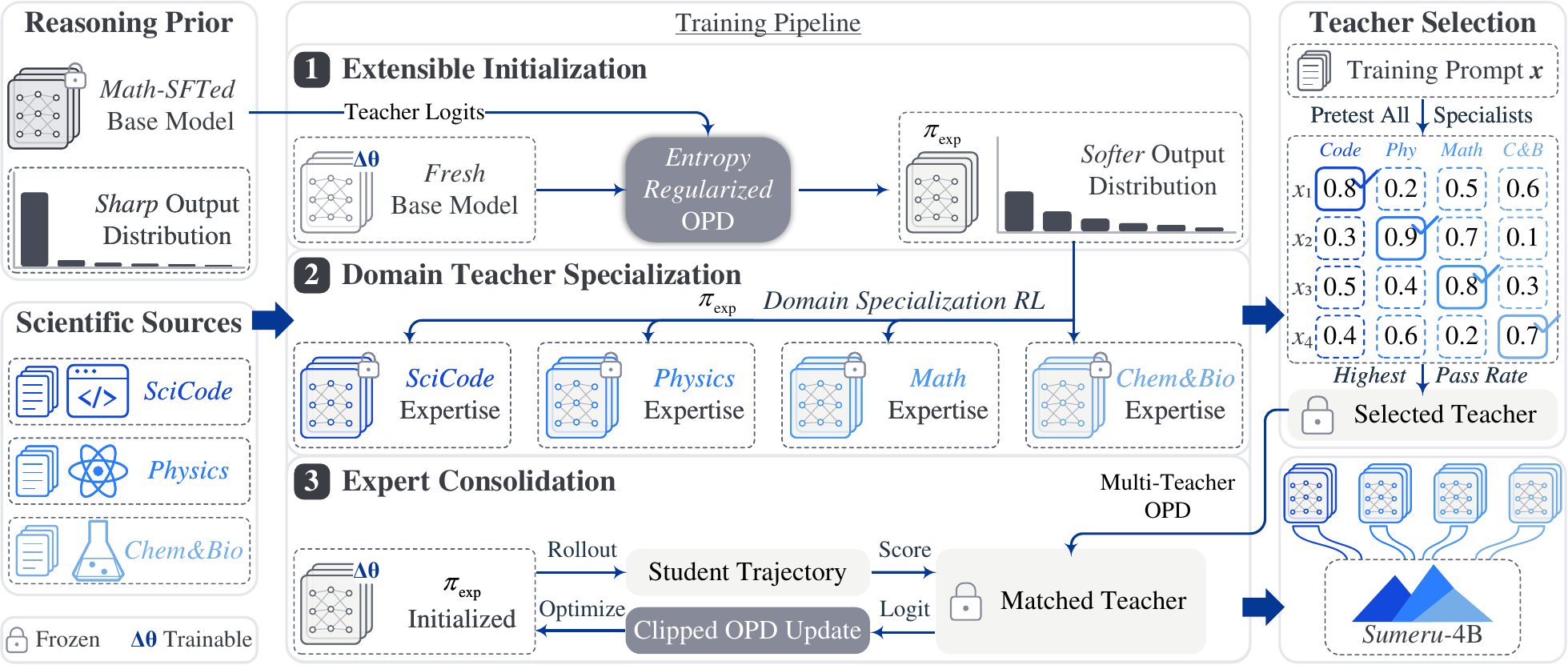}
    \caption{\textbf{Overview of the \ModelName{} training pipeline.}
    \textbf{(1)} ER-OPD transfers the proof prior to the base model, yielding $\pi_{\mathrm{exp}}$.
    \textbf{(2)} Three RL runs yield four specialists. Physics RL produces both the physics and mathematics teachers.
    \textbf{(3)} MOPD combines the four specialists with $\pi_{\mathrm{exp}}$ as a self-teacher. The right panel illustrates selection by highest pass rate.}
    \label{fig:dem-framework}
\end{figure}

As shown in Figure~\ref{fig:dem-framework}, entropy-regularized OPD (ER-OPD) transfers a mathematical proof prior to Qwen3.5-4B ($\pi_0$), yielding $\pi_{\mathrm{exp}}$. Three RL runs yield four specialists. Multi-teacher OPD (MOPD) trains \ModelName{} with these specialists and $\pi_{\mathrm{exp}}$ as a self-teacher. All stages use slime~\cite{zhu2025slime}, with a shared rollout interface for OPD teacher feedback and RL rewards.

\subsection{Preliminaries}
\label{sec:preliminaries}

\paragraph{Adapting post-training to the 4B scale.}
A common approach to multi-domain reasoning combines supervised fine-tuning, specialist training, and distillation~\cite{guo2025deepseek-r1,yang2025qwen3,ma2026mopd}. We modify how the policy enters domain RL and how the resulting specialists supervise the student.
For expert construction, extended proof SFT concentrates probability on a small set of continuations. This limits the range of solutions available to RL~\cite{yue2025doesrl,cui2025entropy}. We use the proof-SFT model as a frozen teacher and regularize the student's entropy during transfer. All specialists then start from the same student and share its architecture and vocabulary.
For expert consolidation, a teacher's average performance in a domain can obscure its strengths on individual questions. We measure these differences before distillation and pair each teacher with a corresponding set of prompts. On proof prompts, the frozen policy $\pi_{\mathrm{exp}}$ serves as a self-teacher.

\paragraph{Notation.}
For a prompt $x\sim\mathcal D$ and response $y=(y_1,\ldots,y_T)$ with prefix $h_t=(x,y_{<t})$, let $\pi_\theta$ denote the trainable policy and $\pi_{\mathrm{old}}$ the frozen rollout snapshot refreshed after each round of updates. A frozen teacher is denoted by $q$, or $q_j$ among $J$ teachers. With a response-token mask $m_t\in\{0,1\}$ excluding padding, the token average and sequence probability are
\begin{equation}
    \langle f_t\rangle_y
    =\frac{\sum_{t=1}^{T}m_t f_t}{\sum_{t=1}^{T}m_t},
    \qquad
    \pi_\theta(y\mid x)=\prod_{t=1}^{T}\pi_\theta(y_t\mid h_t).
    \label{eq:notation}
\end{equation}
Logarithms are natural, $\operatorname{sg}[\cdot]$ denotes stop-gradient, and $c_{\boldsymbol\epsilon}(r)=\operatorname{clip}(r,1-\epsilon_-,1+\epsilon_+)$ clips probability ratios, with superscripts $\mathrm G$ and $\mathrm O$ distinguishing GSPO sequence clipping from OPD bucket clipping.

\paragraph{Supervised fine-tuning (SFT).}
Given reference pairs $\mathcal D_{\mathrm{sup}}=\{(x,y^\star)\}$, SFT minimizes the token-averaged cross-entropy over a minibatch $\mathcal B$,
\begin{equation}
    \mathcal L_{\mathrm{SFT}}(\theta;\mathcal B)
    =-\frac{\sum_{(x,y^\star)\in\mathcal B}\sum_{t=1}^{|y^\star|}
    m_t\log\pi_\theta(y_t^\star\mid x,y_{<t}^\star)}
    {\sum_{(x,y^\star)\in\mathcal B}\sum_{t=1}^{|y^\star|}m_t}.
    \label{eq:sft}
\end{equation}

\paragraph{On-policy distillation (OPD).}
In OPD~\cite{agarwal2024onpolicy}, the student samples a response $y\sim\pi_{\mathrm{old}}(\cdot\mid x)$ for each prompt $x\sim\mathcal D$. The teacher scores the prefixes visited by the student. We denote the expected token average of $D_{\mathrm{KL}}(\pi_\theta(\cdot\mid h_t)\Vert q(\cdot\mid h_t))$ by $\mathcal L_{\mathrm{OPD}}(\theta;q,\mathcal D)$. Section~\ref{sec:entropy-opd} derives the surrogate used for training.

\paragraph{Group sequence policy optimization (GSPO).}
For each prompt $x$, GSPO~\cite{zheng2025gspo} samples $G$ responses $\{y^{(i)}\}_{i=1}^{G}\sim\pi_{\mathrm{old}}(\cdot\mid x)$ and maximizes the clipped sequence-level objective
\begin{equation}
    \mathcal J_{\mathrm{GSPO}}(\theta)
    =\mathbb E_{\substack{x\sim\mathcal D\\\{y^{(i)}\}_{i=1}^{G}\sim\pi_{\mathrm{old}}(\cdot\mid x)}}
    \left[\frac{1}{G}\sum_{i=1}^{G}
    \min\!\left(s_i(\theta)A_i^{\mathrm{G}},
    c_{\boldsymbol\epsilon^{\mathrm G}}(s_i(\theta))A_i^{\mathrm{G}}\right)\right],
    \label{eq:gspo}
\end{equation}
where $s_i(\theta)=(\pi_\theta(y^{(i)}\mid x)/\pi_{\mathrm{old}}(y^{(i)}\mid x))^{1/|y^{(i)}|}$ is the length-normalized sequence probability ratio and $A_i^{\mathrm G}=\operatorname{sg}[(R_i-\mu_R)/(\sigma_R+\delta)]$ normalizes the scalar reward $R_i=R(x,y^{(i)})$ by the group mean $\mu_R$ and standard deviation $\sigma_R$, with $\delta>0$. Unlike GRPO~\cite{shao2024deepseekmath}, GSPO clips sequence ratios rather than per-token ratios.

\paragraph{Multi-teacher on-policy distillation (MOPD).}
Given $J$ frozen teachers $\{q_j\}_{j=1}^{J}$ paired with prompt sets $\{\mathcal D_j\}_{j=1}^{J}$ and mixture weights $\rho_j\geq0$ ($\sum_{j=1}^{J}\rho_j=1$), MOPD~\cite{ma2026mopd} routes each student rollout to its assigned teacher and minimizes the weighted OPD objective
\begin{equation}
    \mathcal L_{\mathrm{MOPD}}(\theta)
    =\sum_{j=1}^{J}\rho_j\,\mathcal L_{\mathrm{OPD}}(\theta;q_j,\mathcal D_j).
    \label{eq:mopd-prelim}
\end{equation}

\subsection{Constructing Compatible Domain Experts}
\label{sec:expert-construction}

We separate learning a proof prior from preparing the policy for domain RL. Proof SFT supplies the teacher's token preferences. ER-OPD transfers these preferences to a student that retains more uncertainty over alternative continuations.

\subsubsection{Extensible Initialization via ER-OPD}
\label{sec:foundation}
\label{sec:entropy-opd}

\begin{figure}[htbp]
    \centering
    \includegraphics[width=\textwidth]{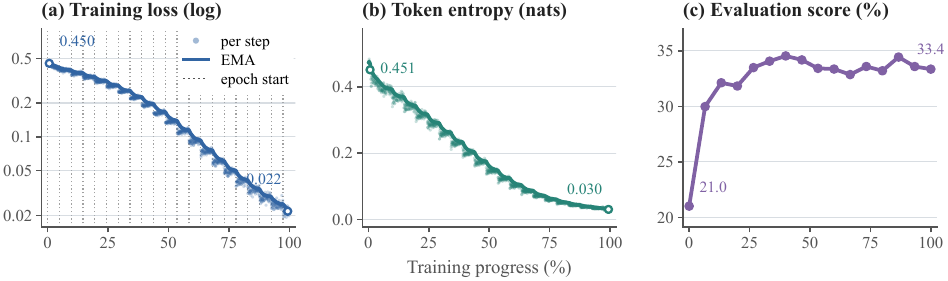}
    \caption{\textbf{Proof-oriented SFT.} Panels show training loss (\textbf{a}), token entropy (\textbf{b}), and the mean of normalized HiPhO score and HLE accuracy (\textbf{c}). Training measurements span steps 1 to 1,500. Evaluation includes the pre-SFT baseline.}
    \label{fig:proof-sft-training}
\end{figure}

\paragraph{Proof-oriented SFT.}
We fine-tune $\pi_0$ on roughly 10K mathematical proof examples using Equation~\eqref{eq:sft}. The schedule comprises 1,500 steps of 128 sequences each, or approximately 20 epochs (Table~\ref{tab:foundation-config}). Figure~\ref{fig:proof-sft-training} shows that the mean of the normalized HiPhO score and HLE accuracy rises from $21.0\%$ before SFT to $30.0\%$ at step 100 and $34.1\%$ at step 500. It then stays near $33\%$ to $35\%$ and finishes at $33.4\%$. Training loss continues to decrease, averaging $0.450$ over the first 20 steps and $0.022$ over the last 20. Mean token entropy falls from $0.451$ to $0.030$ nats over the same windows. The final proof-SFT model $q_{\mathrm{proof}}$ thus makes increasingly concentrated predictions even after evaluation performance levels off.

\paragraph{Entropy-regularized redistillation.}
We freeze $q_{\mathrm{proof}}$ and initialize a new student from $\pi_0$. The student generates responses to prompts from the proof corpus $\mathcal D_{\mathrm{proof}}$. At each prefix $h_t$, the rollout policy selects $\mathcal K_t=\operatorname{TopK}_k(\pi_{\mathrm{old}}(\cdot\mid h_t))$ with $k=20$. We pool the remaining probability mass into a tail bucket $\bot$ and apply a numerical floor to its log-probability~\cite{huang2026tailaware}. The student, rollout policy, and teacher induce distributions $p_{\theta,t}$, $p_{\mathrm{old},t}$, and $q_t$ on the same support $\mathcal B_t=\mathcal K_t\cup\{\bot\}$. For teacher $q$, prompt set $\mathcal D$, and coefficient $\beta\geq0$, we maximize the clipped surrogate
\begin{equation}
    \mathcal J_{\beta}^{(k)}(\theta;q,\mathcal D)
    =\mathbb E_{\substack{x\sim\mathcal D\\y\sim\pi_{\mathrm{old}}(\cdot\mid x)}}\!\Bigl[\bigl\langle
    \sum_{a\in\mathcal B_t}p_{\mathrm{old},t}(a)
    \min\!\bigl\{r_{\theta,t}(a)A_t^q(a),
    c_{\boldsymbol\epsilon^{\mathrm O}}(r_{\theta,t}(a))A_t^q(a)\bigr\}
    +\beta H_t^{(k)}(\pi_\theta)
    \bigr\rangle_y\Bigr],
    \label{eq:entropy-opd}
\end{equation}
where $r_{\theta,t}(a)=p_{\theta,t}(a)/p_{\mathrm{old},t}(a)$ is the bucket probability ratio, $A_t^q(a)=\operatorname{sg}[\log q_t(a)-\log p_{\mathrm{old},t}(a)]$ is the unnormalized reverse-KL advantage, and $H_t^{(k)}(\pi_\theta)=-\sum_{a\in\mathcal B_t}p_{\theta,t}(a)\log p_{\theta,t}(a)\leq\log(k+1)$ is the student's bucket entropy. Setting $\beta=0$ removes the entropy bonus from the surrogate. Before clipping, the distillation term matches the negative reverse-KL gradient at $\pi_\theta=\pi_{\mathrm{old}}$ on $\mathcal B_t$. At a fixed prefix and support, the exact entropy-regularized reverse KL is minimized by the teacher distribution at temperature $1+\beta$. In the unclipped surrogate with frozen advantages, ER-OPD adds a KL penalty on drift from the rollout policy relative to scale-matched teacher softening (Appendix~\ref{app:local-objective-control}).

\begin{figure}[htbp]
    \centering
    \includegraphics[width=\textwidth]{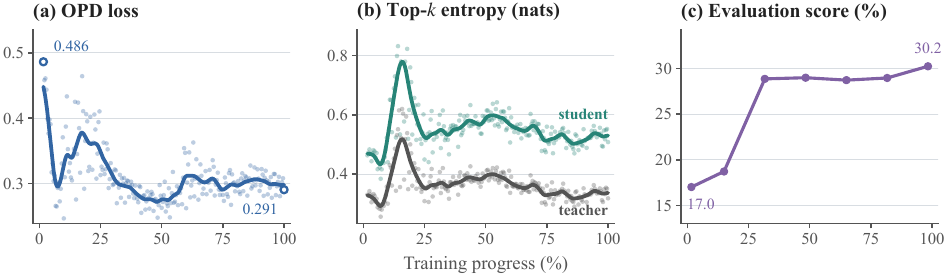}
    \caption{\textbf{ER-OPD training} through the shared checkpoint $\pi_{\mathrm{exp}}$
    after 240 updates, with $\beta=0.5$.
    Evaluation uses the four-suite mean defined in Section~\ref{sec:entropy-ablation}.}
    \label{fig:er-opd-training}
\end{figure}

We maximize $\mathcal J_{\beta}^{(k)}(\theta;q_{\mathrm{proof}},\mathcal D_{\mathrm{proof}})$ with $\beta=0.5$ and four updates per rollout (Table~\ref{tab:foundation-config}). We use the checkpoint after 60 rollouts, or 240 updates, as $\pi_{\mathrm{exp}}$. In Figure~\ref{fig:er-opd-training}, the four-suite mean rises from $17.0\%$ at the first evaluation to $30.2\%$ at update 240. Over the final 20 updates in the figure, mean bucket entropy is $0.53$ nats for the student and $0.34$ for the teacher. Section~\ref{sec:entropy-ablation} compares coefficients over an extended 400-update window.

\subsubsection{Domain Teacher Specialization}
\label{sec:domain-teachers}

We train specialists with three forms of supervision. Physics problems have verifiable sub-answers, chemistry and biology questions have grading rubrics, and scientific programs have executable tests.

\begin{figure}[!t]
    \centering
    \includegraphics[width=\textwidth]{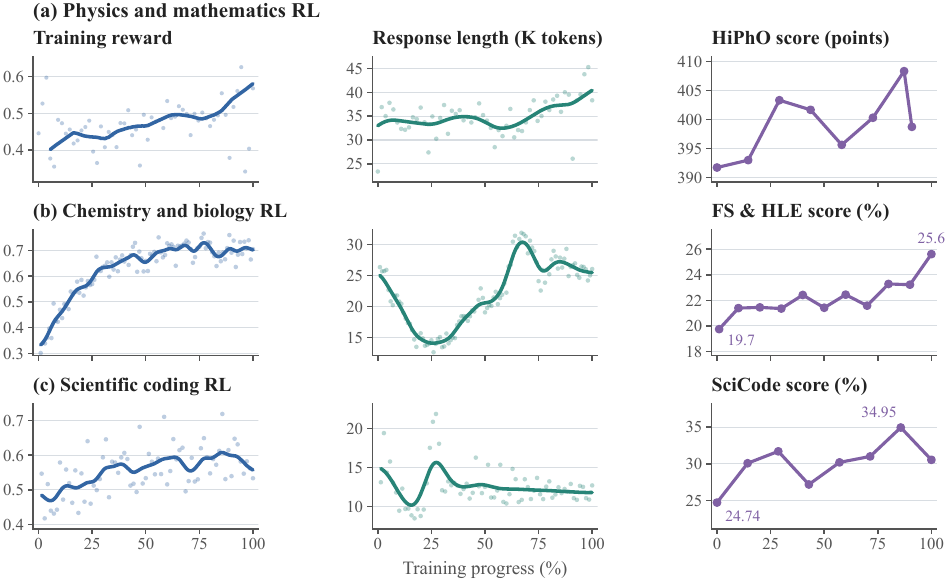}
    \caption{\textbf{Domain teacher RL training trajectories.}
    Each row shows reward, response length, and evaluation score over the indicated training window.
    \textbf{(a)} Physics and mathematics share a run. We report total HiPhO score through step 55.
    \textbf{(b)} Chemistry and biology use mean accuracy across both FrontierScience tracks and HLE through step 100.
    \textbf{(c)} Scientific coding uses SciCode subproblem accuracy through step 70.}
    \label{fig:domain-rl-training}
\end{figure}

\paragraph{Common RL setup.}
All domain teachers initialize from $\pi_{\mathrm{exp}}$ and maximize the GSPO objective in Equation~\eqref{eq:gspo} with asymmetric clipping ($\epsilon_-<\epsilon_+$) to permit larger probability increases on positive-advantage trajectories~\cite{yu2025dapo}, without a reference-KL penalty or entropy bonus. During each rollout step, responses are sampled at temperature $1.0$; active partial rollouts carry unfinished generations across steps and draw completed groups from an over-sampled prompt batch~\cite{zhou2025april}. To account for numerical discrepancies between inference and training engines, we apply truncated importance sampling~\cite{yao2025offpolicy} with token weights $\min(\pi_{\mathrm{old}}(y_t\mid h_t)/\pi_{\mathrm{roll}}(y_t\mid h_t),C)$, where $\pi_{\mathrm{roll}}$ is the inference engine's sampling policy and $C$ caps the weights. All runs use Adam ($\beta_1=0.9$, $\beta_2=0.98$, weight decay $0.1$) with a constant learning rate of $10^{-6}$, and checkpoints are evaluated periodically at temperature $0.6$ and top-$p$ $0.95$. Table~\ref{tab:teacher-rl-config} in Appendix~\ref{app:training} summarizes the per-domain hyperparameters and evaluation schedules, and Figure~\ref{fig:domain-rl-training} tracks all three RL runs.

\paragraph{Physics and mathematics teachers ($q_{\mathrm{phy}}$, $q_{\mathrm{math}}$).}
\label{sec:physics-math-teacher}
Physics olympiad problems combine physical modeling, symbolic derivation, and verifiable answers, making them effective for strengthening both physics and mathematical reasoning. We filter the P1 physics corpus~\cite{chen2025p1} using the mean response length and pass rate estimated over 16 rollouts from $\pi_{\mathrm{exp}}$. Models place $N$ ordered sub-answers in separate \texttt{\textbackslash boxed\{\}} blocks, and predictions $\{\hat a_i\}_{i=1}^{N}$ are scored against references $\{a_i^\star\}_{i=1}^{N}$ by
\begin{equation}
    R_{\mathrm{phy}}(x,y)=\frac{1}{N}\sum_{i=1}^{N}V(\hat a_i,a_i^\star)\in[0,1],
    \label{eq:physics-reward}
\end{equation}
where $V\in\{0,1\}$ pairs rule-based equivalence checking (\texttt{math-verify}~\cite{kydlicek2025mathverify}) with a \texttt{gpt-oss-20b} judge~\cite{openai2025gptoss} following xVerify~\cite{chen2025xverify}. Unlike P1, we invoke the model judge during both training and evaluation to recognize valid symbolic equivalents beyond rule-based matching. Over 55 RL steps, mean response length grows from 33K to 40K tokens (Figure~\ref{fig:domain-rl-training}a). Consistent with P1~\cite{chen2025p1}, later checkpoints with longer derivations transfer strongly to mathematics, whereas earlier checkpoints reach comparable physics accuracy with more concise reasoning. We select an earlier checkpoint as the physics teacher $q_{\mathrm{phy}}$ and a later checkpoint as the mathematics teacher $q_{\mathrm{math}}$.

\paragraph{Chemistry \& Biology teacher ($q_{\mathrm{cb}}$).}
\label{sec:chem-bio-teacher}
Reaction mechanisms, synthetic routes, and biological explanations require partial credit rather than exact symbolic matching. We train $q_{\mathrm{cb}}$ with rubric-based RL~\cite{gunjal2025rubrics} on an internal chemistry and biology corpus filtered for $\pi_{\mathrm{exp}}$. Each problem has a reference answer and a 10-point single-criterion or analytic rubric. Given the problem, reference, rubric, and response, \texttt{gpt-oss-20b} assigns $S_{\mathrm{judge}}(x,y)\in[0,10]$, yielding the normalized reward
\begin{equation}
    R_{\mathrm{rubric}}(x,y)=\frac{1}{10}\,S_{\mathrm{judge}}(x,y)\in[0,1],
    \label{eq:chem-bio-reward}
\end{equation}
with a $0.2$ penalty when the number of boxed answers differs from the required count. For binary accuracy, a judge score of at least 7 out of 10 counts as correct. Over the first 100 RL steps before later instability, smoothed training reward rises from $0.33$ to $0.70$ and the mean FrontierScience and HLE score increases from $19.7\%$ to $25.6\%$ (Figure~\ref{fig:domain-rl-training}b).

\paragraph{Scientific coding teacher ($q_{\mathrm{code}}$).}
\label{sec:coding-teacher}
Unlike the single-turn teachers above, $q_{\mathrm{code}}$ is trained with multi-turn rollouts and executable unit tests on 8,178 SciWalker problems~\cite{li2026sciwalker} across 32 scientific subdomains. Following SciCode~\cite{tian2024scicoderesearchcodingbenchmark}, each problem comprises three to six ordered subproblems whose implementations build on functions written in earlier turns. Each turn conditions on the current subproblem, interface specifications, and previously generated code, receiving a binary reward of $1$ if all unit tests pass within 120 seconds and $0$ otherwise. We sample $G=8$ full trajectories per problem (capped at 128K tokens total) and group responses to the same subproblem for GSPO advantage normalization regardless of differences in preceding code, masking the loss to response reasoning and code tokens. SciCode subproblem accuracy rises from $24.74\%$ before RL to a peak of $34.95\%$ at step 60, which we select as $q_{\mathrm{code}}$ (Figure~\ref{fig:domain-rl-training}c).

\subsection{Consolidating Experts via Teacher-Advantage MOPD}
\label{sec:sumeru-4b}
\label{sec:teacher-advantage-mopd}

The specialists share a tokenizer and architecture, allowing each to score the same student trajectories. Their expertise varies both across and within domains. We first measure this variation, then test how the choice of teacher and distillation objective affects the student.

\subsubsection{Specialist Trade-Offs and Complementarity}
\label{sec:expert-complementarity}

In the teacher-selection study, we evaluate four checkpoints on a common pool of 6,726 questions. The checkpoints are $\pi_{\mathrm{exp}}$, two physics RL checkpoints denoted Physics-A and Physics-B, and the chemistry and biology teacher denoted Chem \& Bio. The pool contains 2,188 chemistry and biology questions, 2,199 physics problems, and 2,339 proof assessments. We sample 16 responses per checkpoint and question, yielding 430,464 responses (Appendix~\ref{app:expert-protocol}).

\begin{figure}[htbp]
    \centering
    \includegraphics[width=\textwidth]{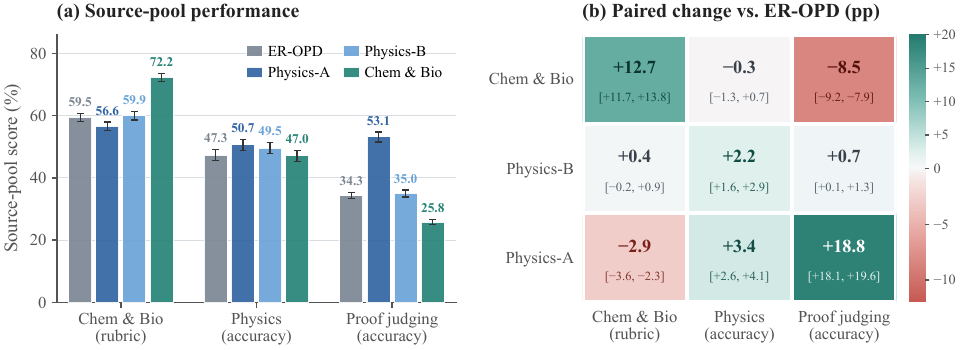}
    \caption{\textbf{Domain specialization at 4B yields complementary gains and off-domain regressions.} Panel \textbf{(a)} shows mean rubric scores for Chem \& Bio and accuracy for physics and proof judging on a 0 to 100 scale. Panel \textbf{(b)} shows paired changes from $\pi_{\mathrm{exp}}$. Brackets give bootstrap intervals over questions.}
    \label{fig:expert-capability-matrix}
\end{figure}

The highest-scoring teacher depends on the task (Figure~\ref{fig:expert-capability-matrix} and Table~\ref{tab:reviewed-expert-matrix}). Relative to $\pi_{\mathrm{exp}}$, Chem \& Bio raises the mean rubric score in its domain from $59.52$ to $72.24$, while proof-judging accuracy falls from $34.31\%$ to $25.79\%$. Physics-A improves physics accuracy from $47.31\%$ to $50.67\%$ and proof-judging accuracy from $34.31\%$ to $53.12\%$. On 77 physics questions, only Chem \& Bio succeeds in at least 8 of 16 attempts. These questions show that domain labels alone can miss useful teacher expertise (Appendix~\ref{app:expert-complementarity}).

\subsubsection{Data Selection Outweighs Objective Design}
\label{sec:mopd-data-selection}

We compare two objectives and two ways of constructing teacher-prompt pairs in four development runs. All runs use the same four teachers and start from $\pi_{\mathrm{exp}}$. \emph{Vanilla MOPD} uses the assigned teacher's OPD advantages directly. \emph{RelativeADV} reweights them according to the teacher's token probabilities relative to the other teachers. \emph{Manual Data} uses manually assigned pairs. \emph{ADV Data} assigns each question offline to the teacher with the most successful responses. Appendix~\ref{app:mopd-data-selection} details the prompt pools and filtering.

Table~\ref{tab:mopd-data-vs-objective} averages four benchmarks over six common checkpoints. Switching objectives on the same 4,000 manually assigned prompts changes the mean by $0.05$. Moving to ADV Data raises the mean from $50.39$ to $51.81$ for Vanilla MOPD and from $50.44$ to $51.68$ for RelativeADV. Under both objectives, the gain from ADV Data exceeds the gap between objectives on Manual Data. We use Vanilla MOPD with teacher-advantage data for final consolidation.

\begin{table}[htbp]
\centering
\small
\caption{MOPD development runs. Scores average FrontierScience-Olympiad, normalized HiPhO, HLE, and IMO-AnswerBench equally over six shared checkpoints. Both objectives use the same Manual Data. The ADV Data runs differ in prompt filtering (Appendix~\ref{app:mopd-data-selection}).}
\label{tab:mopd-data-vs-objective}
\setlength{\tabcolsep}{8pt}
\renewcommand{\arraystretch}{1.15}
\begin{tabular}{@{}lrrr@{}}
\toprule
Objective & Manual Data & ADV Data & ADV $-$ Manual \\
\midrule
RelativeADV & 50.44 & 51.68 & +1.24 \\
Vanilla MOPD & 50.39 & \textbf{51.81} & \textbf{+1.42} \\
\midrule
Vanilla $-$ RelativeADV & $-$0.05 & +0.13 & -- \\
\bottomrule
\end{tabular}
\end{table}

\subsubsection{Consolidating Four Specialists and a Self-Teacher}

\paragraph{Offline teacher assignment.}
Final consolidation uses five teachers. We pair the four specialists $q_{\mathrm{phy}}$, $q_{\mathrm{math}}$, $q_{\mathrm{cb}}$, and $q_{\mathrm{code}}$ with prompt sets $\mathcal D_j^{\mathrm{adv}}$ that reflect their measured strengths. A frozen copy of $\pi_{\mathrm{exp}}$ serves as a self-teacher on proof prompts. Each prompt set has a fixed teacher, and each student trajectory receives token-level feedback from that teacher alone.

The student starts from $\pi_{\mathrm{exp}}$. On proof prompts, the self-teacher and student initially assign identical probabilities to every bucket, giving zero distillation advantage. As the student adapts to the specialists, the self-teacher provides a fixed reference for retaining the proof prior.

\paragraph{Consolidation objective and training.}
We implement the teacher mixture in Equation~\eqref{eq:mopd-prelim} by maximizing the surrogate in Equation~\eqref{eq:entropy-opd} with $\beta=0$, teacher temperature $1$, and symmetric clipping $\epsilon^{\mathrm O}_-=\epsilon^{\mathrm O}_+=0.2$. For $J=5$ teachers, the objective is
\begin{equation}
    \mathcal J_{\mathrm{MOPD}}^{(k)}(\theta)
    =\sum_{j=1}^{J}\rho_j\,
    \mathcal J_{0}^{(k)}\bigl(\theta;q_j,\mathcal D_j^{\mathrm{adv}}\bigr),
    \label{eq:mopd-final}
\end{equation}
where $\rho_j$ denotes the prompt-mixture weight. The student generates one response per prompt. We unroll multi-turn coding trajectories into per-turn prefixes scored by $q_{\mathrm{code}}$. Table~\ref{tab:mopd-config} details the training setup, which uses no entropy bonus, reference KL, or outcome reward. Partial rollouts omit prompt over-sampling to avoid under-sampling longer coding trajectories, and multi-turn contexts can reach 256K tokens. The final MOPD stage yields \ModelName{}, a single dense 4B model that requires neither routing nor teacher calls at inference.

\section{Experiments}
\label{sec:experiments}

We evaluate the final \ModelName{} checkpoint on eight scientific and six broader reasoning benchmarks. We compare it with compact baselines, larger reference models, and its five teachers. We then examine how the entropy coefficient and model size affect proof transfer before domain RL.

\subsection{Evaluation Setup}
\label{sec:setup}

\paragraph{Benchmarks.}
We report accuracy on FrontierScience-Olympiad, total scores on FrontierScience-Research~\cite{wang2026frontierscience} and Humanity's Last Exam (HLE)~\cite{2026hle}, and the mean exam score across 13 HiPhO exams~\cite{yu2025hiphofarmllmshumans}. For IMO-ProofBench~\cite{luong2025robustmathematicalreasoning}, AIME 2025, AMO-Bench~\cite{an2025amobenchlargelanguagemodels}, and SciCode~\cite{tian2024scicoderesearchcodingbenchmark}, we use the respective benchmark metrics. Table~\ref{tab:general-reasoning} covers six additional reasoning benchmarks.

\paragraph{Baselines.}
We re-evaluate all baselines, including seven larger models in the 8B to 40B group and nine compact models (Table~\ref{tab:performance-comparison}). The compact group includes Qwen3.5-2B~\cite{qwen2026qwen352b}, our base model Qwen3.5-4B~\cite{qwen3.5}, MiniCPM5-2B~\cite{minicpm5_2026}, Spark-X2.5-4B~\cite{sparkx25_2026}, gemma-4-E2B-it and gemma-4-E4B-it~\cite{gemmateam2026gemma4}, VibeThinker-3B~\cite{vibethinker3b2026}, DASD-4B-Thinking~\cite{dasd2026}, and Ministral-3-3B-R~\cite{ministral3_2026}.

\paragraph{Evaluation protocol.}
We generate four responses per question without tools or retrieval. We average the four scores for each question (avg@4) before aggregating across the benchmark.

We use top-$p$ $0.95$ and a default temperature of $0.6$. The default generation limit is 250,000 tokens, subject to the model's context window. HLE uses temperature $1.0$ and a 240,000-token limit. SciCode applies the 250,000-token limit per step and uses unit tests to grade 288 steps across 65 problems.

All models follow the same scoring rules within each benchmark. The default judges are GPT-5 for both FrontierScience tracks, Gemini-2.5-Flash for HiPhO, o3-mini for HLE, DeepSeek-V4-Flash for IMO-ProofBench, and GPT-OSS-20B for AIME 2025 and AMO-Bench.

\subsection{Main Results}
\label{sec:preliminary-comparison}

Figure~\ref{fig:performance-comparison} highlights selected compact baselines. Table~\ref{tab:performance-comparison} reports the full comparison. The same \ModelName{} checkpoint outperforms all nine compact baselines and Qwen3.5-9B on every scientific benchmark. Across both size groups, it ranks first on AMO-Bench and second on FrontierScience-Research, IMO-ProofBench, and AIME 2025.

\begin{table}[htbp]
\centering
\begin{threeparttable}
\caption{Scientific reasoning results by model size. Shading marks the best compact model in each column. \textbf{Bold} and \underline{underline} mark the two highest distinct scores across both groups. Superscripts show changes from Qwen3.5-4B. FS-O and FS-R denote the Olympiad and Research tracks of FrontierScience. HiPhO reports the mean exam score. ProofBench and AIME refer to IMO-ProofBench and AIME 2025.}
\label{tab:performance-comparison}
\definecolor{CompactBestBg}{HTML}{E9EFF5}
\fontsize{8}{9.6}\selectfont
\setlength{\tabcolsep}{2pt}
\renewcommand{\arraystretch}{1.06}
\newcommand{\cbest}[1]{\multicolumn{1}{>{\columncolor{CompactBestBg}[\tabcolsep][2pt]}c}{#1}}
\newcommand{\dsupdelta}[1]{\textsuperscript{\,#1}}
\newcommand{\grouphead}[1]{\multicolumn{9}{@{}l}{\itshape #1}}
\begin{tabularx}{\textwidth}{@{}X*{8}{c}@{}}
\toprule
Model & FS-O & FS-R & HiPhO & HLE & ProofBench & AIME & AMO-Bench & SciCode \\
\midrule
\grouphead{8B to 40B reference models} \\
DRIFT-8B-Physics~\cite{drift2026} & 11.00 & 10.50 & 14.70 & 3.50 & 8.50 & 55.80 & 16.50 & 24.70 \\
Ministral-3-8B-R~\cite{ministral3_2026} & 12.00 & 17.60 & 11.30 & 4.30 & 5.00 & 35.80 & 7.00 & 4.70 \\
Qwen3.5-9B~\cite{qwen3.5} & 55.00 & 25.70 & 31.30 & 15.80 & 25.40 & 77.50 & 34.50 & 25.50 \\
Qwen3.5-35B-A3B~\cite{qwen3p5_35b_a3b_2026} & \textbf{64.50} & 26.80 & \textbf{38.50} & \underline{19.60} & 31.30 & 94.20 & 53.00 & 40.50 \\
GPT-OSS-20B~\cite{openai2025gptoss} & 40.75 & 25.44 & 24.63 & 7.60 & 19.11 & 80.83 & 25.00 & 34.81 \\
Inkling-2-Mini~\cite{thinkingmachines2026inkling2mini} & 61.25 & 20.97 & 37.56 & \textbf{28.06} & \textbf{63.45} & \textbf{95.83} & 39.00 & \textbf{46.27} \\
Muse-Glimmer-30B~\cite{museglimmerteam2026museglimmer30b} & \underline{61.75} & \textbf{30.75} & \underline{37.61} & 18.28 & 34.29 & 91.67 & 50.00 & \underline{42.62} \\
\midrule
\grouphead{Compact models ($\leq$4B)} \\
Qwen3.5-2B~\cite{qwen2026qwen352b} & 6.75 & 5.31 & 9.48 & 4.70 & 4.35 & 11.67 & 0.00 & 1.91 \\
Qwen3.5-4B~\cite{qwen3.5} & 42.00 & 18.70 & 31.00 & 11.60 & 20.40 & 80.30 & 32.00 & 11.60 \\
DASD-4B-Thinking~\cite{dasd2026} & 34.00 & 17.60 & 22.60 & 8.00 & 20.80 & 82.50 & 35.00 & 20.60 \\
gemma-4-E2B-it~\cite{gemmateam2026gemma4} & 10.00 & 13.79 & 12.87 & 5.08 & 4.76 & 31.67 & 2.00 & 21.27 \\
gemma-4-E4B-it~\cite{gemmateam2026gemma4} & 15.50 & 15.40 & 16.64 & 4.94 & 3.99 & 40.00 & 6.50 & 26.04 \\
MiniCPM5-2B~\cite{minicpm5_2026} & 17.00 & 12.50 & 16.00 & 8.60 & 22.10 & 80.80 & 41.50 & 26.10 \\
VibeThinker-3B~\cite{vibethinker3b2026} & 38.00 & 17.50 & 26.30 & 11.10 & 36.40 & 94.20 & \underline{60.00} & 21.50 \\
Ministral-3-3B-R~\cite{ministral3_2026} & 8.00 & 10.70 & 9.40 & 5.50 & 4.90 & 29.20 & 4.50 & 7.60 \\
Spark-X2.5-4B~\cite{sparkx25_2026} & 37.00 & 13.80 & 24.80 & 15.00 & 32.30 & 91.70 & 43.00 & 14.30 \\
\textbf{\ModelName{} (ours)} & \cbest{59.00\dsupdelta{+17.00}} & \cbest{\underline{27.40}\dsupdelta{+8.70}} & \cbest{34.60\dsupdelta{+3.60}} & \cbest{18.12\dsupdelta{+6.52}} & \cbest{\underline{44.40}\dsupdelta{+24.00}} & \cbest{\underline{95.00}\dsupdelta{+14.70}} & \cbest{\textbf{63.00}\dsupdelta{+31.00}} & \multicolumn{1}{>{\columncolor{CompactBestBg}[\tabcolsep][0pt]}c@{}}{32.51\dsupdelta{+20.91}} \\
\bottomrule
\end{tabularx}
\end{threeparttable}
\end{table}

\paragraph{Science and physics.}
On FrontierScience-Olympiad, Qwen3.5-4B is the strongest compact baseline at $42.00\%$ accuracy. \ModelName{} reaches $59.00\%$. On the rubric-graded research subtasks of FrontierScience-Research, the score rises from $18.70$ to $27.40$, ahead of Qwen3.5-35B-A3B at $26.80$. On HLE, \ModelName{} scores $18.12$, compared with $15.00$ for the strongest compact baseline, Spark-X2.5-4B, and $18.28$ for Muse-Glimmer-30B. Across the 13 HiPhO exams, \ModelName{} improves the mean score from $31.00$ to $34.60$, exceeding Qwen3.5-9B at $31.30$.

\paragraph{Mathematics and scientific coding.}
The largest gains over Qwen3.5-4B occur on AMO-Bench and IMO-ProofBench. On AMO-Bench, \ModelName{} nearly doubles the base score from $32.00$ to $63.00$. VibeThinker-3B ranks second across both size groups with $60.00$. On IMO-ProofBench, the score rises from $20.40$ to $44.40$, compared with $36.40$ for VibeThinker-3B, the strongest compact baseline. On AIME 2025, \ModelName{} scores $95.00$, ahead of VibeThinker-3B at $94.20$ and behind Inkling-2-Mini at $95.83$. On SciCode, \ModelName{} improves from $11.60$ to $32.51$, exceeding MiniCPM5-2B by $6.41$.

\paragraph{Retention of specialist performance.}
Each of the five teachers achieves the highest score among teachers on at least one benchmark (Table~\ref{tab:teacher-comparison}). The physics teacher leads on FrontierScience-Olympiad and HiPhO, the mathematics teacher on all three mathematics benchmarks, and the chemistry and biology teacher on FrontierScience-Research. The coding teacher leads on SciCode, while the self-teacher $\pi_{\mathrm{exp}}$ leads on HLE.

\ModelName{} matches the best teacher on FrontierScience-Olympiad at $59.00\%$ accuracy and surpasses the coding teacher on SciCode, scoring $32.51$ against $32.20$. On each of the other six benchmarks, the gap to the best teacher is at most $2.87$. Relative to its starting policy $\pi_{\mathrm{exp}}$, the student improves on six benchmarks, ties on AIME 2025, and scores $0.35$ lower on HLE. Its largest gains over $\pi_{\mathrm{exp}}$ are $7.51$ on SciCode and $5.70$ on FrontierScience-Research.

\begin{table}[htbp]
\centering
\begin{threeparttable}
\caption{Comparison with the five teachers. \emph{Teacher best} reports the highest teacher score in each column. Superscripts give the difference between \ModelName{} and that score. Bold and underline mark the best and second-best distinct scores among the six models.}
\label{tab:teacher-comparison}
\fontsize{8}{9.6}\selectfont
\setlength{\tabcolsep}{2pt}
\renewcommand{\arraystretch}{1.1}
\newcommand{\dsupdelta}[1]{\textsuperscript{\,#1}}
\begin{tabular*}{\textwidth}{@{\extracolsep{\fill}}l*{8}{c}@{}}
\toprule
Model & FS-O & FS-R & HiPhO & HLE & ProofBench & AIME & AMO-Bench & SciCode \\
\midrule
ER-OPD (self-teacher) & \underline{57.80} & 21.70 & 33.96 & \textbf{18.47} & 41.69 & 95.00 & 62.50 & 25.00 \\
Physics & \textbf{59.00} & 25.56 & \textbf{36.65} & 17.67 & \underline{45.00} & \underline{96.67} & 51.00 & 24.74 \\
Math & 56.80 & 22.90 & \underline{36.30} & 17.56 & \textbf{47.27} & \textbf{97.50} & \textbf{64.00} & 28.60 \\
Chemistry \& Biology & 55.75 & \textbf{28.83} & 34.17 & 16.00 & 33.81 & 90.00 & 54.00 & 24.34 \\
Scientific coding & 46.25 & 17.92 & 29.44 & 10.74 & 20.00 & 77.50 & 27.00 & \underline{32.20} \\
\midrule
\textit{Teacher best} & 59.00 & 28.83 & 36.65 & 18.47 & 47.27 & 97.50 & 64.00 & 32.20 \\
\textbf{\ModelName{} (ours)} & \textbf{59.00}\dsupdelta{0.00} & \underline{27.40}\dsupdelta{$-$1.43} & 34.60\dsupdelta{$-$2.05} & \underline{18.12}\dsupdelta{$-$0.35} & 44.40\dsupdelta{$-$2.87} & 95.00\dsupdelta{$-$2.50} & \underline{63.00}\dsupdelta{$-$1.00} & \textbf{32.51}\dsupdelta{+0.31} \\
\bottomrule
\end{tabular*}
\end{threeparttable}
\end{table}

\Needspace{8\baselineskip}
\subsection{Broader Reasoning}
\label{sec:general-reasoning}
We use the same checkpoint to test whether the gains extend beyond scientific tasks. \ModelName{} outperforms all nine compact baselines on each of the six benchmarks in Table~\ref{tab:general-reasoning}.

\begin{table}[htbp]
\centering
\begin{threeparttable}
\caption{Broader reasoning results. Bold and underline mark the best and second-best scores. Superscripts show changes from Qwen3.5-4B.}
\label{tab:general-reasoning}
\fontsize{8}{9.6}\selectfont
\setlength{\tabcolsep}{1pt}
\renewcommand{\arraystretch}{1.1}
\newcommand{\dsupdelta}[1]{\textsuperscript{\,#1}}
\begin{tabular*}{\textwidth}{@{\extracolsep{\fill}}l*{6}{c}@{}}
\toprule
Model & \makecell[c]{ZebraLogic\\[-1pt]{\scriptsize (Logic)}} & \makecell[c]{BBEH Mini\\[-1pt]{\scriptsize (Broad reasoning)}} & \makecell[c]{FinanceReasoning Hard\\[-1pt]{\scriptsize (Finance)}} & \makecell[c]{MedXpertQA\\[-1pt]{\scriptsize (Medicine)}} & \makecell[c]{MuSR\\[-1pt]{\scriptsize (Commonsense)}} & \makecell[c]{LEXam\\[-1pt]{\scriptsize (Law)}} \\
\midrule
VibeThinker-3B~\cite{vibethinker3b2026} & 77.71 & 21.03 & 58.51 & 17.08 & 59.50 & 32.42 \\
DASD-4B-Thinking~\cite{dasd2026} & 66.15 & 20.43 & 65.02 & 18.83 & 61.17 & 44.67 \\
Ministral-3-3B-R~\cite{ministral3_2026} & 55.83 & 13.59 & 39.39 & 12.17 & 59.75 & 25.67 \\
Qwen3.5-2B~\cite{qwen2026qwen352b} & 26.56 & 4.29 & 29.94 & 10.50 & 37.83 & 16.00 \\
gemma-4-E4B~\cite{gemmateam2026gemma4} & 70.73 & 30.54 & 61.76 & 19.58 & 60.58 & 48.50 \\
gemma-4-E2B~\cite{gemmateam2026gemma4} & 64.58 & 17.93 & 54.41 & 15.75 & 60.00 & 40.33 \\
Spark-X2.5-4B~\cite{sparkx25_2026} & 76.56 & 28.75 & 53.78 & 15.75 & 63.83 & 33.92 \\
MiniCPM5-2B~\cite{minicpm5_2026} & 77.71 & 12.55 & 53.99 & 17.25 & \underline{64.08} & 33.42 \\
Qwen3.5-4B~\cite{qwen3.5} & \underline{79.06} & \underline{34.35} & \underline{78.38} & \underline{30.18} & 63.07 & \underline{50.87} \\
\textbf{\ModelName{} (ours)} & \textbf{96.25}\dsupdelta{+17.19} & \textbf{48.21}\dsupdelta{+13.86} & \textbf{82.23}\dsupdelta{+3.85} & \textbf{32.11}\dsupdelta{+1.93} & \textbf{64.54}\dsupdelta{+1.47} & \textbf{52.30}\dsupdelta{+1.43} \\
\bottomrule
\end{tabular*}
\end{threeparttable}
\end{table}

The largest gains over Qwen3.5-4B occur on ZebraLogic~\cite{lin2025zebralogic}, where a solution must satisfy multiple interacting clues, and BBEH Mini~\cite{kazemi2025bbeh}, which spans diverse reasoning tasks. Scores rise from $79.06$ to $96.25$ and from $34.35$ to $48.21$, respectively. The gains are smaller on FinanceReasoning Hard~\cite{tang2025financereasoning}, MedXpertQA~\cite{zuo2025medxpertqa}, MuSR~\cite{sprague2023musr}, and LEXam~\cite{fan2025lexam}, ranging from $1.43$ on LEXam to $3.85$ on FinanceReasoning Hard.

\subsection{Effect of Entropy Regularization}
\label{sec:entropy-ablation}
\begin{figure}[htbp]
    \centering
    \includegraphics[width=\textwidth]{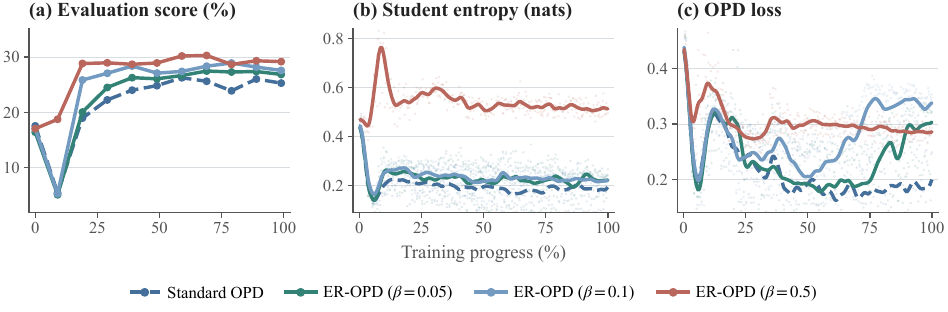}
    \caption{\textbf{Effect of the entropy coefficient in on-policy distillation.}}
    \label{fig:entropy-opd-ablation}
\end{figure}

We compare Standard OPD with ER-OPD at $\beta\in\{0.05,0.1,0.5\}$ over 400 optimizer updates, with one training run per setting. Figure~\ref{fig:entropy-opd-ablation} reports the mean across four evaluation suites. We give equal weight to the normalized HiPhO score averaged across 13 exams, accuracy on each FrontierScience track, and accuracy on the HLE subset. We average four decoding replicates at each checkpoint. The training panels show student entropy over the top 20 tokens and the tail bucket, and OPD loss before entropy regularization and loss scaling. We smooth both training curves with a centered Gaussian kernel of standard deviation four updates.

At update 400, the last evaluation in this window, Standard OPD reaches $25.29\%$. ER-OPD reaches $26.87\%$ at $\beta=0.05$, $27.59\%$ at $\beta=0.1$, and $29.19\%$ at $\beta=0.5$. The standard deviation across decoding replicates falls from $2.17\%$ for Standard OPD to $0.79\%$ at $\beta=0.5$. Over updates 351 to 400, mean student entropy is $0.190$ nats for Standard OPD and $0.512$ nats at $\beta=0.5$. Appendix~\ref{app:reviewed-coverage} examines how often multiple samples yield a correct solution. Appendix~\ref{app:entropy-boundaries} examines the effect of increasing $\beta$ to $5$.

\subsection{Entropy Regularization Across Model Sizes}
\label{sec:entropy-scaling}

\begin{figure}[htbp]
    \centering
    \includegraphics[width=\textwidth]{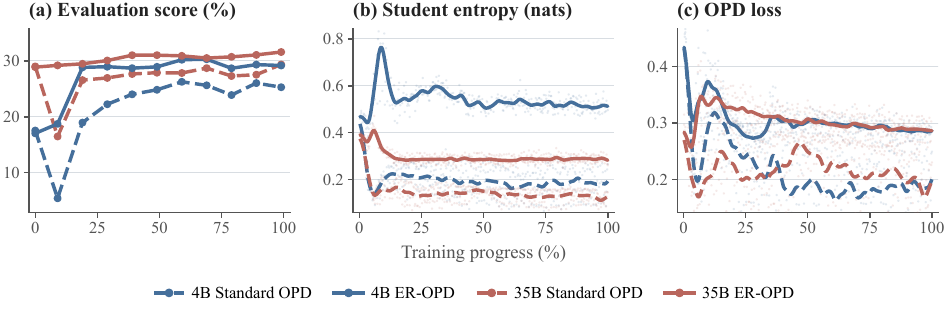}
    \caption{\textbf{Entropy-regularized OPD across model sizes.}
    Dashed and solid curves show Standard OPD and ER-OPD with $\beta=0.5$, respectively.}
    \label{fig:entropy-opd-scaling}
\end{figure}

We repeat the comparison between Standard OPD and ER-OPD at $\beta=0.5$ with Qwen3.5-35B-A3B under the 400-update protocol of Section~\ref{sec:entropy-ablation}. Figure~\ref{fig:entropy-opd-scaling} labels models by total parameter count. The 35B mixture-of-experts model activates 3B parameters per token.

At update 400, ER-OPD raises the four-suite mean from $25.29\%$ to $29.19\%$ at 4B and from $29.37\%$ to $31.60\%$ at 35B. Over updates 351 to 400, mean student entropy rises from $0.190$ to $0.512$ nats at 4B and from $0.126$ to $0.288$ nats at 35B. Both models retain more predictive uncertainty and achieve higher evaluation scores under ER-OPD.

\begingroup
\setlength{\parskip}{0.75ex}
\setlength{\intextsep}{9pt plus2pt minus2pt}
\setlength{\textfloatsep}{12pt plus2pt minus2pt}
\titlespacing*{\section}{0pt}{2.2ex plus2pt minus1pt}{5pt}
\titlespacing*{\subsection}{0pt}{1.6ex plus2pt minus1pt}{5pt}
\titlespacing*{\paragraph}{0pt}{1.2ex plus1pt minus1pt}{0.7em}
\section{Analysis and Discussion}
\label{sec:analysis-discussion}

The coefficient study establishes that ER-OPD improves the four-suite mean while retaining higher student entropy. We next examine whether this combination depends on the training stage, how alternative OPD objectives compare, and whether the entropy difference persists when the models see identical prefixes.

\subsection{Where to Apply Entropy Regularization}
\label{sec:entropy-placement}

In Figure~\ref{fig:entropy-placement}, only the OPD comparison shows both higher training entropy and a higher normalized HiPhO score. The three stages differ in how they guide probability toward useful continuations.

\paragraph{Proof SFT.}
Cross-entropy rewards the demonstrated token without ranking alternatives (Equation~\eqref{eq:sft}). A strong entropy bonus spreads probability across alternatives, including errors. Mean reference negative log-likelihood rises from $0.255$ to $0.738$ over steps 480 to 500. At step 500, the HiPhO truncation rate rises from $4.32\%$ to $61.09\%$. At step 900, the regularized model scores $13.41\%$ against $57.41\%$ for proof SFT.

\paragraph{Proof-prior OPD.}
The teacher scores every bucket in Equation~\eqref{eq:entropy-opd}. At a fixed prefix and support, the exact optimum is proportional to $q_t(a)^{1/(1+\beta)}$, preserving the teacher's ranking while flattening the distribution. Appendix~\ref{app:local-objective-control} contrasts the resulting updates with teacher softening. At update 400, ER-OPD with $\beta=0.5$ raises HiPhO performance from $45.59\%$ to $54.92\%$ and bucket entropy from $0.236$ to $0.508$ nats relative to Standard OPD.

\paragraph{Physics RL.}
We compare regularized RL after proof SFT with unregularized RL after ER-OPD. The runs start with similar HiPhO scores of $60.68\%$ and $60.39\%$, respectively, despite first-step entropies of $0.090$ and $0.417$ nats. At step 56, the last common evaluation step, the model trained with ER-OPD scores $62.56\%$ against $59.56\%$ for regularized RL. The last evaluations occur at steps 90 and 88, respectively, with scores of $62.35\%$ and $59.85\%$.

GSPO assigns one advantage per response. When rewards within a group are identical, all task advantages vanish (Equation~\eqref{eq:gspo}). The entropy bonus still acts on both critical decisions and routine tokens~\cite{wang2025forkingtokens}. Applying it during OPD lets the teacher guide these choices before RL begins.

\begin{figure}[!t]
    \centering
    \includegraphics[width=0.93\textwidth]{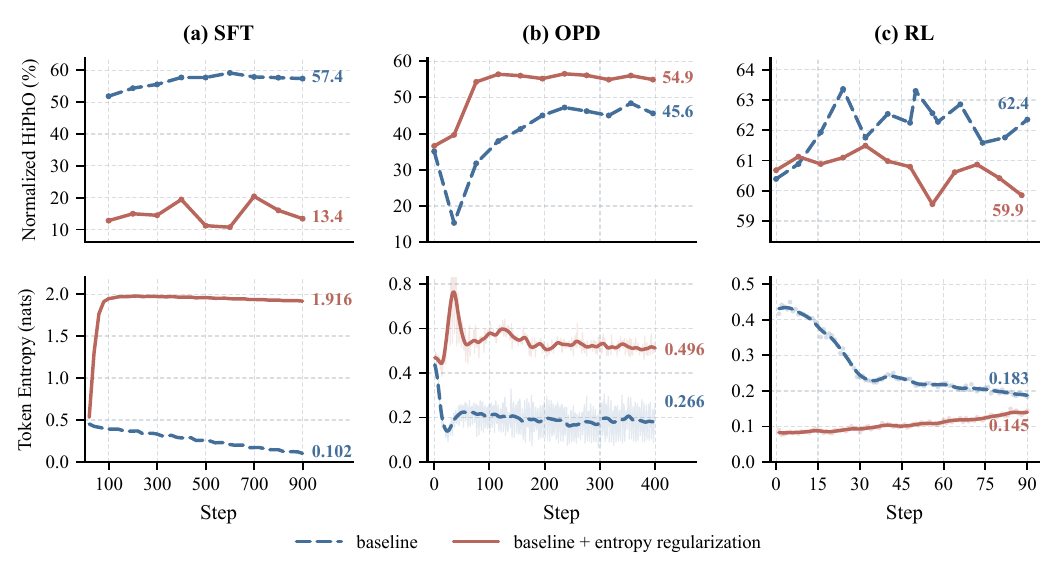}
    \caption{\textbf{Entropy regularization by stage.} Top: mean normalized HiPhO score over 13 exams. Bottom: token entropy with unsmoothed endpoints. In (a), the baseline reports full-vocabulary entropy and the regularized run reports bucket entropy. In (c), the blue curve starts from ER-OPD and the red curve from proof SFT. Steps count optimizer updates for SFT and OPD and rollout cycles for RL.}
    \label{fig:entropy-placement}
\end{figure}

\subsection{Comparison with Alternative OPD Objectives}
\label{sec:opd-method-comparison}

We compare ER-OPD with two alternatives that modify token-level supervision. Generalized OPD (GOPD)~\cite{yang2026gopd} adjusts the teacher reward relative to KL regularization. Entropy-Aware OPD (EOPD)~\cite{jin2026eopd} adds forward-KL supervision at prefixes with high teacher entropy. Figure~\ref{fig:opd-method-comparison} compares Standard OPD, ER-OPD at $\beta=0.5$, GOPD at reward scales $1.2$ and $0.67$, and EOPD under the protocol of Section~\ref{sec:entropy-ablation}.

ER-OPD leads on both metrics. Its four-suite mean reaches $29.19\%$ at update 400 and its student entropy averages $0.512$ nats over updates 351 to 400. The closest method in mean score is GOPD at scale $1.2$, with a mean of $27.54\%$. The standard deviations across decoding replicates are $0.79\%$ for ER-OPD and $0.96\%$ for this GOPD setting.

The ordering changes for the other methods. GOPD at scale $1.2$ has the lowest entropy at $0.172$ nats. Reducing the scale to $0.67$ raises entropy to $0.219$ nats and lowers accuracy to $20.46\%$. Standard OPD reaches $25.29\%$ accuracy and $0.190$ nats, while EOPD reaches $21.23\%$ and $0.180$ nats. The lower scale thus increases entropy while reducing accuracy.

\begin{figure}[!t]
    \centering
    \includegraphics[width=\textwidth]{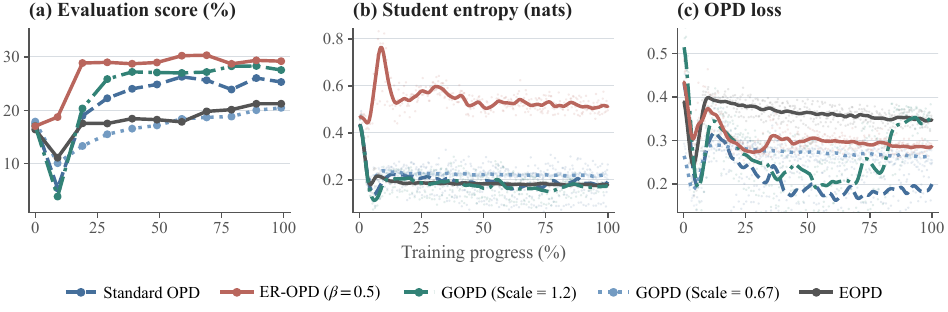}
    \caption{\textbf{Comparison of OPD objectives.} ER-OPD achieves the highest final evaluation score and retains the highest mean student entropy over the last 50 updates.}
    \label{fig:opd-method-comparison}
\end{figure}

\paragraph{Comparison with teacher softening.}
The fixed-prefix optimum in Section~\ref{sec:entropy-opd} suggests softening the teacher at temperature $1+\beta$. The two approaches give the same initial gradient after loss scaling. With frozen advantages, however, teacher softening fixes the feedback for the rollout, while ER-OPD updates the entropy gradient as the student changes. Before clipping, the difference is a KL penalty on drift from the rollout policy (Equation~\eqref{eq:er-soft-surrogate}).

At update 400, ER-OPD reaches $29.19\%$ against $26.26\%$ for the scale-matched softened teacher at $T=1.5$. Mean student entropy over updates 351 to 400 is $0.512$ and $0.304$ nats, respectively. Appendix~\ref{app:local-objective-control} derives the penalty and traces the two updates on identical prefixes.

\Needspace{6\baselineskip}
\subsection{Predictive Uncertainty and Solution Coverage}
\label{sec:matched-prefix-analysis}

The training curves compare models on their own generations. To hold the context fixed, we evaluate $\pi_0$, $q_{\mathrm{proof}}$, and $\pi_{\mathrm{exp}}$ on the same 64 prefixes. Each of 32 scientific prompts contributes two prefixes, taken after 1,024 and 2,048 response tokens (Appendix~\ref{app:prefix-protocol}).

On identical prefixes, mean full-vocabulary entropy falls from $0.562$ nats for the base model to $0.134$ after proof SFT and recovers to $0.277$ after ER-OPD (Figure~\ref{fig:matched-prefix-distributions}). Conditional entropy among the top 20 tokens also rises from $0.134$ to $0.272$ nats. Table~\ref{tab:reviewed-prefix} shows that less than $0.1\%$ of the probability mass lies outside the top 20 tokens for both models. The mean probability of the most likely token rises from $81.98\%$ in the base model to $94.62\%$ after proof SFT, then falls to $90.50\%$ after ER-OPD. The student thus assigns more probability to alternatives than the proof teacher while remaining more concentrated than the base model.

\begin{figure}[H]
    \centering
    \includegraphics[width=\textwidth]{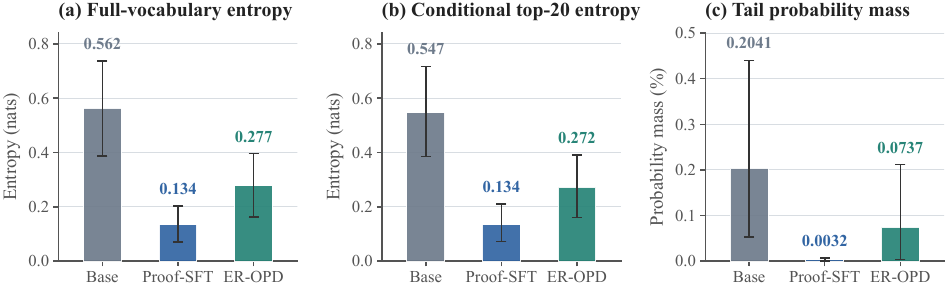}
    \caption{\textbf{Predictive uncertainty on identical prefixes.} Bars show means over 64 prefixes from 32 prompts. Error bars give 95\% bootstrap intervals over prompts.}
    \label{fig:matched-prefix-distributions}
\end{figure}

To examine exploration at the level of complete solutions, we compare ER-OPD and Standard OPD on 100 FrontierScience-Olympiad questions with four samples each at update 480 (Table~\ref{tab:reviewed-coverage}). With four attempts, ER-OPD solves 74 questions and Standard OPD solves 71. The two models solve 62 of the same questions, with 12 solved only by ER-OPD and nine only by Standard OPD. The gain also appears with a single attempt, as pass@1 rises from $50.25\%$ to $53.00\%$. Mean response length remains nearly unchanged at 40.99K tokens for Standard OPD and 40.91K for ER-OPD.

\section{Conclusion}
\label{sec:conclusion}

\ModelName{} combines the expertise of four specialists in a single dense 4B model. At both 4B and 35B, ER-OPD transfers a proof prior with higher student entropy and higher mean reasoning accuracy than Standard OPD. During consolidation, matching prompts to teacher strengths yields larger gains than switching distillation objectives. The student matches its physics teacher on FrontierScience-Olympiad and surpasses its coding teacher on SciCode. The same checkpoint outperforms all nine compact baselines across eight scientific and six broader reasoning benchmarks. An important next step is to evaluate these capabilities together on research problems that require the model to derive a prediction, implement a simulation, and reconcile the numerical result with the derivation.

\endgroup

\clearpage
\phantomsection
\begingroup
\sloppy
\printbibliography[heading=bibintoc]
\endgroup

\clearpage
\begingroup
\setlength{\parskip}{0.65ex}
\setlength{\intextsep}{8pt plus2pt minus2pt}
\setlength{\textfloatsep}{13pt plus2pt minus3pt}
\linespread{0.97}\selectfont
\titlespacing*{\section}{0pc}{2.4ex plus3pt minus2pt}{5pt}
\titlespacing*{\subsection}{0pc}{1.65ex plus2pt minus1pt}{2pt}
\titlespacing*{\subsubsection}{0pc}{1.35ex plus2pt minus1pt}{2pt}
\appendix
\addtocontents{toc}{\protect\setcounter{tocdepth}{2}}
\section{Training and Testing Data}
\label{app:data}

\subsection{Proof-Oriented SFT Data}
The proof-SFT corpus contains 10,000 records: 5,238 problem-solving prompts and 4,762 solution-assessment prompts. Each record contains a prompt, a reasoning trace, and a final response.

Table~\ref{tab:proof-sft-corpus-statistics} reports untruncated lengths with the Qwen3.5-4B tokenizer. A prompt joins the system and user messages with a newline. The assistant total sums the separately tokenized reasoning and final response fields. Adding the prompt gives the full record, totaling 226.96M tokens across the corpus.

\begin{table}[H]
\centering
\small
\setlength{\tabcolsep}{4pt}
\renewcommand{\arraystretch}{1.12}
\caption{Token lengths in the proof SFT corpus. $N$ counts training records.}
\label{tab:proof-sft-corpus-statistics}
\begin{tabular*}{\textwidth}{@{\extracolsep{\fill}}lrrrrr@{}}
\toprule
Text field & $N$ & Mean & Median & Min & Max \\
\midrule
Prompt & 10,000 & 1,498.8 & 1,050 & 311 & 6,871 \\
Assistant reasoning & 10,000 & 19,820.5 & 12,398 & 249 & 126,899 \\
Final response & 10,000 & 1,376.7 & 1,072 & 5 & 5,975 \\
Assistant total & 10,000 & 21,197.2 & 13,617 & 293 & 129,825 \\
Full record & 10,000 & 22,696.0 & 15,321.5 & 729 & 130,743 \\
\bottomrule
\end{tabular*}
\end{table}

Appendix~\ref{app:case-proof-sft} presents a problem, its recorded reasoning, and the final response from this corpus.

\subsection{Domain-Specific RL Data}
Table~\ref{tab:training-corpus-statistics} summarizes token lengths for selected subsets of the domain datasets described in Section~\ref{sec:domain-teachers}. The physics subset comprises 715 problems with 982 reference sub-answers and up to eight sub-answers per problem.

The Chem \& Bio subset contains 2,188 problems, each paired with a reference answer and a rubric. Of these, 1,356 use reference matching and 832 use analytic rubrics.

The balanced SciWalker subset used for consolidation comprises 500 problems with 2,318 subproblems and 6,993 test cases.

We use the tokenizer and counting protocol of Table~\ref{tab:proof-sft-corpus-statistics}. For physics and Chem \& Bio, we measure the length of each reference answer after joining its parts with newlines. For scientific coding, we report lengths separately for the initial prompt and each subproblem description.

\begin{table}[H]
\centering
\small
\setlength{\tabcolsep}{4pt}
\renewcommand{\arraystretch}{1.12}
\caption{Token lengths in selected subsets of the domain datasets. $N$ counts problems or individual coding subproblems.}
\label{tab:training-corpus-statistics}
\begin{tabular*}{\textwidth}{@{\extracolsep{\fill}}llrrrrr@{}}
\toprule
Corpus & Text field & $N$ & Mean & Median & Min & Max \\
\midrule
Physics & Prompt & 715 & 619.2 & 427 & 95 & 26,708 \\
 & Reference answers & 715 & 37.4 & 27 & 1 & 234 \\
\addlinespace
Chem \& Bio & Prompt & 2,188 & 73.6 & 52 & 12 & 461 \\
 & Reference answer & 2,188 & 39.2 & 27 & 1 & 545 \\
\addlinespace
Scientific coding & Initial prompt & 500 & 465.3 & 449 & 335 & 849 \\
 & Subproblem description & 2,318 & 47.7 & 36.5 & 4 & 422 \\
\bottomrule
\end{tabular*}
\end{table}

Appendix~\ref{app:case-domain-rl} presents example questions and reference answers from the domain training corpora.

\subsection{Training-Time Evaluations}
ER-OPD evaluations use four samples per question on HiPhO, both FrontierScience tracks, and 99 text-only HLE questions. Physics RL uses four samples on HiPhO and one on FrontierScience-Olympiad. Chemistry and biology RL uses four per question. All three evaluations use temperature $0.6$ and top-$p$ $0.95$, with a 160K-token limit for physics RL and 96K otherwise. SciCode evaluation allows 32K tokens with a 300-second timeout (Table~\ref{tab:teacher-rl-config}).

\section{Training and Implementation Details}
\label{app:training}

\subsection{Proof SFT and ER-OPD}

\begin{table}[H]
\centering
\small
\renewcommand{\arraystretch}{1.12}
\caption{Training configurations for proof SFT and ER-OPD.}
\label{tab:foundation-config}
\begin{tabular}{@{}>{\RaggedRight\arraybackslash}p{0.19\textwidth}>{\RaggedRight\arraybackslash}p{0.37\textwidth}>{\RaggedRight\arraybackslash}p{0.37\textwidth}@{}}
\toprule
 & proof-SFT model ($q_{\mathrm{proof}}$) & ER-OPD ($\pi_{\mathrm{exp}}$) \\
\midrule
Initialization & Qwen3.5-4B ($\pi_0$) & Qwen3.5-4B ($\pi_0$) \\
Data & $\approx$10K proof samples & Prompts of the same corpus \\
Supervision & Reference responses, token-level cross-entropy & Frozen $q_{\mathrm{proof}}$, top-20-plus-tail OPD \\
Regularization & No entropy regularization & Top-20-plus-tail entropy with $\beta=0.5$ \\
Schedule & 1,500 steps of 128 sequences over about 20 epochs & Rollouts of 256 prompts, 4 updates per rollout \\
Maximum length & 64K tokens & 32K response tokens \\
Sampling & Reference responses & 1 response per prompt, temperature 1.0 \\
Optimizer & Adam ($\beta_1{=}0.9$, $\beta_2{=}0.95$), weight decay 0.1 & Adam ($\beta_1{=}0.9$, $\beta_2{=}0.98$), weight decay 0.1 \\
Learning rate & $10^{-5}$, 10\% warmup, cosine decay to $10^{-6}$ & $10^{-6}$, constant \\
\bottomrule
\end{tabular}
\end{table}

\subsection{Domain Teacher Training}

\begingroup
\small
\renewcommand{\arraystretch}{1.12}
\setlength{\LTcapwidth}{\textwidth}
\setlength{\LTpre}{\medskipamount}
\setlength{\LTpost}{\medskipamount}
\begin{longtable}{@{}>{\RaggedRight\arraybackslash}p{0.14\textwidth}>{\RaggedRight\arraybackslash}p{0.255\textwidth}>{\RaggedRight\arraybackslash}p{0.255\textwidth}>{\RaggedRight\arraybackslash}p{0.255\textwidth}@{}}
\caption{RL configurations of the domain teachers. All start from $\pi_{\mathrm{exp}}$ and use the shared optimization in Section~\ref{sec:domain-teachers}.}\label{tab:teacher-rl-config}\\
\toprule
 & Physics RL ($q_{\mathrm{phy}}$, $q_{\mathrm{math}}$) & Chem \& Bio RL ($q_{\mathrm{cb}}$) & Coding RL ($q_{\mathrm{code}}$) \\
\midrule
\endfirsthead
\multicolumn{4}{@{}l@{}}{\footnotesize Table~\thetable\ continued} \\
\toprule
 & Physics RL ($q_{\mathrm{phy}}$, $q_{\mathrm{math}}$) & Chem \& Bio RL ($q_{\mathrm{cb}}$) & Coding RL ($q_{\mathrm{code}}$) \\
\midrule
\endhead
\midrule
\multicolumn{4}{@{}r@{}}{\footnotesize Continued on next page} \\
\endfoot
\bottomrule
\endlastfoot
Primary data & $\approx$2.2K physics problems from the P1 training corpus & $\approx$6K internal chemistry and biology problems with rubrics & 8,178 SciWalker problems with three to six subproblems each \\
Reward & Fraction of correct sub-answers in Eq.~\eqref{eq:physics-reward}; math-verify and a gpt-oss-20b judge & Rubric score of a gpt-oss-20b judge divided by 10 in Eq.~\eqref{eq:chem-bio-reward}; answer-count penalty 0.2 & 1 if all subproblem unit tests pass, otherwise 0; 120-second timeout \\
Rollout & 128 prompts $\times$ 8 responses; at most 128K response tokens; $2\times$ prompt over-sampling & 128 prompts $\times$ 16 responses; at most 96K response tokens & 32 problems $\times$ 8 trajectories, grouped by subproblem; at most 128K tokens per trajectory, no per-turn limit \\
Optimization & $\epsilon_-=10^{-3}$, $\epsilon_+=3\times10^{-3}$; 4 updates per rollout & $\epsilon_-=10^{-3}$, $\epsilon_+=3\times10^{-3}$; 4 updates per rollout & $\epsilon_-=3\times10^{-4}$, $\epsilon_+=4\times10^{-4}$; 150 RL steps; gradient norm 1.0; importance-weight threshold $C=2$ \\
Evaluation & Every 8 rollouts on HiPhO and FrontierScience-Olympiad; at most 160K tokens & Every 10 rollouts on HiPhO, FrontierScience, and subsets of HLE and SUPERChem; at most 96K tokens & SciCode; at most 32K tokens; 300-second timeout \\

\end{longtable}
\endgroup

\subsection{Multi-Teacher Consolidation}

\begin{table}[H]
\centering
\small
\renewcommand{\arraystretch}{1.12}
\caption{Training configuration of MOPD consolidation for \ModelName{}.}
\label{tab:mopd-config}
\begin{tabular}{@{}>{\RaggedRight\arraybackslash}p{0.22\textwidth}>{\RaggedRight\arraybackslash}p{0.70\textwidth}@{}}
\toprule
Setting & Value \\
\midrule
Initialization & ER-OPD checkpoint $\pi_{\mathrm{exp}}$ \\
Teachers & $q_{\mathrm{phy}}$, $q_{\mathrm{math}}$, $q_{\mathrm{cb}}$, $q_{\mathrm{code}}$, and $\pi_{\mathrm{exp}}$; fixed routing by prompt set \\
Objective & Top-20-plus-tail OPD (Eq.~\eqref{eq:mopd-final}), $\epsilon^{\mathrm O}_-=\epsilon^{\mathrm O}_+=0.2$, teacher temperature 1.0 \\
Regularization & No entropy regularization, no reference KL, and no outcome reward \\
Rollout & 128 prompts $\times$ 1 response, temperature 1.0, at most 64K response tokens; partial rollouts without prompt over-sampling \\
Updates & 4 optimizer updates per rollout \\
Optimizer & Adam ($\beta_1{=}0.9$, $\beta_2{=}0.98$), weight decay 0.1, learning rate $10^{-6}$, constant \\
Evaluation & Every 10 rollouts on nine benchmarks \\
\bottomrule
\end{tabular}
\end{table}

\section{Additional Analyses of ER-OPD}
\label{app:reviewed-analysis}

\subsection{Predictive Distributions on Matched Prefixes}
\label{app:prefix-protocol}

We select 32 distinct scientific prompts in SHA-256 hash order, 16 from each of the Standard OPD and ER-OPD evaluations. For each prompt, we append the first 1,024 or 2,048 tokens of its first sampled response. We evaluate $\pi_0$, $q_{\mathrm{proof}}$, and $\pi_{\mathrm{exp}}$ on the same 64 prefixes at temperature $1.0$, averaging over offsets and then prompts.

Table~\ref{tab:reviewed-prefix} compares the full-vocabulary measure in Section~\ref{sec:matched-prefix-analysis} with the bucket entropy in Equation~\eqref{eq:entropy-opd}. The latter rises from $0.134$ nats after proof SFT to $0.274$ after ER-OPD. Restricting the distribution to the top 20 tokens and renormalizing gives a similar increase, from $0.134$ to $0.272$ nats.

\begin{table}[H]
\centering
\small
\renewcommand{\arraystretch}{1.15}
\caption{Entropy in nats and probability mass outside each model's top 20 tokens.}
\label{tab:reviewed-prefix}
\begin{tabular*}{\textwidth}{@{\extracolsep{\fill}}lrrrr@{}}
\toprule
Checkpoint & Full vocabulary & Top 20 + tail & Top 20 only & Tail (\%) \\
\midrule
Base & 0.562 & 0.553 & 0.547 & 0.2041 \\
Proof SFT & 0.134 & 0.134 & 0.134 & 0.0032 \\
ER-OPD & 0.277 & 0.274 & 0.272 & 0.0737 \\
\bottomrule
\end{tabular*}
\end{table}

\subsection{Correct-Solution Coverage and Generation Length}
\label{app:reviewed-coverage}

We measure solution coverage and response length on 100 FrontierScience-Olympiad prompts using four responses per prompt after 120 rollouts, corresponding to 480 optimizer updates. For $n$ sampled responses and $c$ correct responses, $\text{pass@}k = 1-\binom{n-c}{k}/\binom{n}{k}$, with $\binom{n-c}{k}=0$ when $n-c<k$.

Mean response lengths are similar for Standard OPD and ER-OPD at $\beta=0.5$ (Table~\ref{tab:reviewed-coverage}). ER-OPD raises pass@1 from $50.25\%$ to $53\%$ and pass@4 from $71\%$ to $74\%$. It covers 12 additional questions and loses coverage on nine.

\begin{table}[htbp]
\centering
\small
\renewcommand{\arraystretch}{1.15}
\caption{Correct-solution coverage on FrontierScience-Olympiad after 480 optimizer updates.}
\label{tab:reviewed-coverage}
\begin{tabular}{@{}lrrrrr@{}}
\toprule
Configuration & Pass@1 & Pass@2 & Pass@4 & Tokens (k) & Truncated (\%) \\
\midrule
Standard OPD & 50.25 & 61.17 & 71.00 & 40.99 & 6.75 \\
$\beta=0.05$ & 49.50 & 59.67 & 67.00 & 41.85 & 8.00 \\
$\beta=0.1$ & 49.00 & 59.83 & 69.00 & 42.69 & 7.25 \\
$\beta=0.5$ & 53.00 & 64.00 & 74.00 & 40.91 & 7.25 \\
Soft teacher with $T=1.5$ & 47.75 & 56.50 & 63.00 & 35.16 & 6.00 \\
\bottomrule
\end{tabular}
\par\smallskip
\begin{minipage}{0.97\textwidth}
\footnotesize Pass@$k$ is in percent. Mean length is in thousands of tokens. Each setting uses one training run.
\end{minipage}
\end{table}

\subsection{Choosing the Entropy Coefficient}
\label{app:entropy-boundaries}

At update 200, $\beta=0.5$ yields $0.537$ nats of bucket entropy and $51.25\%$ accuracy on FrontierScience-Olympiad. Increasing $\beta$ to $5$ drives entropy to $2.963$ nats, near the ceiling of $\log 21 \simeq 3.045$. All 400 responses reach the 96,000-token limit without a correct answer. This contrast supports the choice of $\beta=0.5$ in Section~\ref{sec:entropy-ablation}.

\subsection{Entropy Regularization Beyond Teacher Softening}
\label{app:local-objective-control}

At a fixed prefix on $\mathcal B_t$, let $p=p_{\theta,t}$, $p_{\rm old}=p_{\mathrm{old},t}$, and $T_\beta=1+\beta$. Softening the teacher to $\widetilde q_t(a)=q_t(a)^{1/T_\beta}/Z_t$ with normalizer $Z_t$ gives the exact identity
\begin{equation}
 D_{\mathrm{KL}}(p\Vert q_t)-\beta H(p)
 =T_\beta D_{\mathrm{KL}}(p\Vert\widetilde q_t)-T_\beta\log Z_t.
 \label{eq:reviewed-soft-teacher-identity}
\end{equation}
The optimum is $\widetilde q_t$. Before clipping, Equation~\eqref{eq:entropy-opd} maximizes $J_\beta(p;q_t)=\mathbb E_p[\log q_t-\log p_{\rm old}]+\beta H(p)$ per prefix. Substituting $\log q_t=T_\beta(\log\widetilde q_t+\log Z_t)$ gives
\begin{equation}
 J_\beta(p;q_t)
 = T_\beta J_0(p;\widetilde q_t)
 -\beta D_{\mathrm{KL}}(p\Vert p_{\rm old})+T_\beta\log Z_t.
 \label{eq:er-soft-surrogate}
\end{equation}
At $p=p_{\rm old}$, $J_\beta$ and the scaled surrogate $T_\beta J_0$ have the same gradient with respect to the student logits. As $p$ changes, ER-OPD recomputes the entropy gradient, penalizing drift from $p_{\rm old}$, while the softened advantages stay fixed.

After four local updates on 64 prefixes (Figure~\ref{fig:reviewed-objective-control}), ER-OPD retains higher mean entropy with clipping, $0.226$ versus $0.184$ nats, and without clipping, $0.135$ versus $0.120$ nats. The corresponding mean $L_1$ distances between policies are $0.042$ and $0.024$.

In 4B training, the four-suite mean at update 400 rises from $26.26\%$ with a scale-matched soft teacher at $T=1.5$ to $29.19\%$ with ER-OPD at $\beta=0.5$ (Section~\ref{sec:opd-method-comparison}). At update 480, FrontierScience-Olympiad pass@4 rises from $63\%$ to $74\%$ (Table~\ref{tab:reviewed-coverage}).

\begin{figure}[H]
    \centering
    \includegraphics[width=0.86\textwidth]{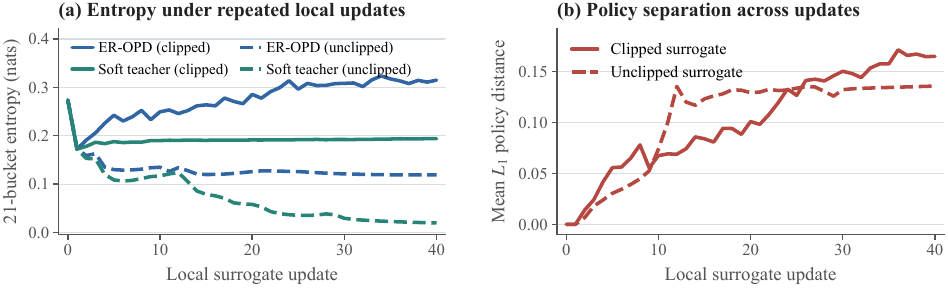}
    \caption{\textbf{Local updates.} We compare $\beta=0.5$ and scale-matched $T_\beta=1.5$ over 40 steps of size $2.0$. Solid curves use clipping width $0.2$ and dashed curves omit clipping.}
    \label{fig:reviewed-objective-control}
\end{figure}

\section{Teacher Specialization and MOPD Consolidation}
\label{app:teacher-consolidation}

\subsection{Expert Evaluation Protocol}
\label{app:expert-protocol}

The four checkpoints in Section~\ref{sec:expert-complementarity} sample 16 responses per question using shared seeds, temperature $1.0$, top-$p$ $1.0$, and a 250,000-token completion cap. We average response scores per question. The Chem \& Bio pool uses rubric scores divided by ten, with scores of at least $7/10$ counted as successes for coverage. Physics uses symbolic verification of the extracted answer with a model-based fallback. For proof judging, we score the final boxed label by exact match over $\{0,1,6,7\}$.

\subsection{Specialist Strengths and Complementarity}
\label{app:expert-complementarity}

Physics-A has the highest mean physics accuracy at $50.67\%$ (Table~\ref{tab:reviewed-expert-matrix}). We define unique coverage as success in at least 8 of 16 attempts by exactly one checkpoint. Chem \& Bio uniquely covers 380 questions in its own domain and 77 in physics. Physics-A uniquely covers 128 proof assessments.

\begin{table}[H]
\centering
\small
\renewcommand{\arraystretch}{1.15}
\caption{Scores on the teacher-selection pool. Gains are computed from unrounded scores relative to the ER-OPD seed.}
\label{tab:reviewed-expert-matrix}
\begin{tabular}{@{}llrr@{}}
\toprule
Source & Checkpoint & Score & Gain \\
\midrule
\multirow{4}{*}{Chem \& Bio} & ER-OPD seed & 59.52 & +0.00 \\
 & Physics-A & 56.60 & $-$2.92 \\
 & Chem \& Bio & 72.24 & +12.72 \\
 & Physics-B & 59.90 & +0.37 \\
\cmidrule(lr){1-4}
\multirow{4}{*}{Physics} & ER-OPD seed & 47.31 & +0.00 \\
 & Physics-A & 50.67 & +3.36 \\
 & Chem \& Bio & 47.04 & $-$0.27 \\
 & Physics-B & 49.53 & +2.21 \\
\cmidrule(lr){1-4}
\multirow{4}{*}{Proof judging} & ER-OPD seed & 34.31 & +0.00 \\
 & Physics-A & 53.12 & +18.81 \\
 & Chem \& Bio & 25.79 & $-$8.51 \\
 & Physics-B & 34.98 & +0.67 \\
\bottomrule
\end{tabular}
\par\smallskip
\begin{minipage}{0.97\textwidth}
\footnotesize Chem \& Bio uses normalized rubric scores. Physics and proof judging use accuracy.
\end{minipage}
\end{table}

We recompute the best score per question after excluding each teacher in turn (Figure~\ref{fig:expert-empirical-contribution}). Removing Chem \& Bio lowers the mean maximum by $12.24$ in its domain and $2.87$ in physics. Removing Physics-A lowers it by $13.77$ on proof judging.

\begin{figure}[H]
    \centering
    \includegraphics[width=\textwidth]{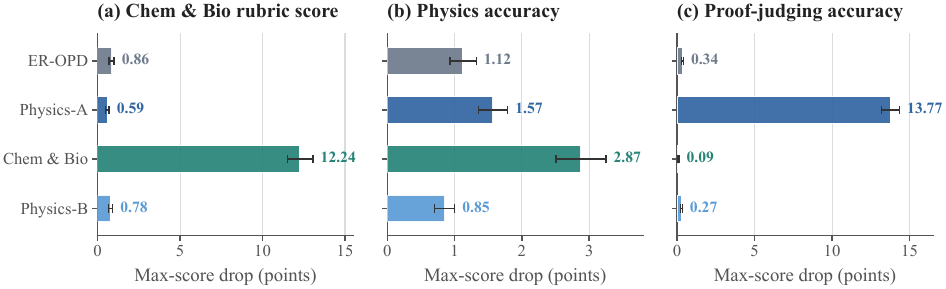}
    \caption{\textbf{Leave-one-out contributions to the pool maximum.} Each bar shows the average drop in the best per-question score after removing one checkpoint. Scores use the 0 to 100 scale in Table~\ref{tab:reviewed-expert-matrix}.}
    \label{fig:expert-empirical-contribution}
\end{figure}

\paragraph{Matching teachers to prompts.}
\label{app:teacher-routing-analysis}

We use eight responses per question to select a teacher either for each question or for the entire domain. We score the selected teachers on the remaining eight responses, swap the two halves, and average both directions over 200 shared splits. Per-question selection improves scores in Chem \& Bio and physics. In proof judging, assigning Physics-A to the entire domain yields higher accuracy (Table~\ref{tab:reviewed-routing}). This distinction motivates measuring the strengths of individual teachers before constructing prompt sets.

\begin{table}[htbp]
\centering
\small
\renewcommand{\arraystretch}{1.15}
\caption{Teacher-selection granularity under complementary 8/8 response splits. Scores and gains use the same 0 to 100 scale as Table~\ref{tab:reviewed-expert-matrix}.}
\label{tab:reviewed-routing}
\begin{tabular}{@{}lrrr@{}}
\toprule
Source & Domain best & Per question & Gain \\
\midrule
Chem \& Bio & 72.24 & 74.86 & +2.62 \\
Physics & 50.67 & 54.24 & +3.57 \\
Proof judging & 53.12 & 48.81 & $-$4.31 \\
\bottomrule
\end{tabular}
\end{table}

\subsection{MOPD Data-Selection Comparison}
\label{app:mopd-data-selection}

The four MOPD runs in Section~\ref{sec:mopd-data-selection} share the initial student $\pi_{\mathrm{exp}}$, four teachers, a learning rate of $10^{-6}$, a 64K response cap, $k=20$, and four updates per rollout. Both Manual Data runs use the same 4,000 prompts. ADV Data pairs each prompt with the teacher that succeeds most often. Vanilla MOPD uses all 6,726 prompts. RelativeADV retains the 5,667 with at least one successful response across teachers.

Table~\ref{tab:mopd-data-vs-objective} weights FrontierScience-Olympiad, HiPhO, HLE, and IMO-AnswerBench equally after averaging normalized HiPhO scores over 13 exams. We average the scores at the checkpoints after 10, 40, 50, 60, 70, and 80 rollouts. At each checkpoint, at least $95\%$ of responses per benchmark have valid grades, which we use for scoring.

Switching objectives on the same Manual Data changes the student score by $0.05$. Switching to ADV Data yields larger gains under both objectives, with $1.42$ for Vanilla MOPD and $1.24$ for RelativeADV.

\section{Training Data Case Studies}
\label{app:training-case-studies}

\subsection{Proof-Oriented SFT}
\label{app:case-proof-sft}

The reasoning and final response come from the same SFT record. Repeated numerical checks and restatements in the reasoning are omitted.

\begingroup
\definecolor{ProofCaseFrame}{HTML}{475460}
\definecolor{ProofTraceBlue}{HTML}{466D9C}
\definecolor{ProofAnswerGreen}{HTML}{467566}
\tcbset{proof trace panel/.style={
    enhanced, boxrule=0.5pt, arc=3pt, fonttitle=\bfseries,
    coltitle=white, fontupper=\small,
    left=8pt, right=8pt, top=5pt, bottom=5pt,
    toptitle=3pt, bottomtitle=3pt, before skip=6pt, after skip=2pt,
}}
\begin{tcolorbox}[
    proof trace panel,
    colframe=ProofCaseFrame, colback=black!3, colbacktitle=ProofCaseFrame,
    title={Training case study: A cyclic inequality},
]
\textbf{Problem.} Prove that for all positive real numbers $a,b,c$,
\[
    \sum_{\mathrm{cyc}}\frac{ab}{a+b}
    \leq \frac{3(ab+bc+ca)}{2(a+b+c)}.
\]
\end{tcolorbox}

\begin{tcolorbox}[proof trace panel, breakable, title={Recorded reasoning},
    title after break={Recorded reasoning (continued)},
    colframe=ProofTraceBlue, colbacktitle=ProofTraceBlue, colback=ProofTraceBlue!9]
The inequality $ab/(a+b)\leq (a+b)/4$ follows from $(a+b)^2\geq 4ab$. Summing gives the upper bound $(a+b+c)/2$. The desired bound is tighter: $(a+b+c)^2\geq 3(ab+bc+ca)$ implies that $3(ab+bc+ca)/[2(a+b+c)]$ is at most $(a+b+c)/2$.

Rather than bounding each term directly, multiply the target inequality by $2(a+b+c)$. Each term now expands as
\[
    (a+b+c)\frac{ab}{a+b}=ab+\frac{abc}{a+b}.
\]
Summing cyclically gives $2(ab+bc+ca)+2abc\sum_{\mathrm{cyc}}1/(a+b)$ on the left. Cancel $2(ab+bc+ca)$ to obtain $2abc\sum_{\mathrm{cyc}}1/(a+b)\leq ab+bc+ca$. Dividing by $abc>0$ and using $(ab+bc+ca)/(abc)=1/a+1/b+1/c$ gives
\[
    2\sum_{\mathrm{cyc}}\frac{1}{a+b}
    \leq \frac{1}{a}+\frac{1}{b}+\frac{1}{c}.
\]
The bound $1/a+1/b\geq 2/(a+b)$ yields only $\sum_{\mathrm{cyc}}1/a\geq\sum_{\mathrm{cyc}}1/(a+b)$ after summation. The reduced inequality requires twice this lower bound. We need $1/x+1/y\geq 4/(x+y)$ for each pair. This follows from the inequality relating the arithmetic and harmonic means and can also be checked algebraically:
\[
    \frac{1}{x}+\frac{1}{y}-\frac{4}{x+y}
    =\frac{(x-y)^2}{xy(x+y)}\geq 0.
\]
Apply this to $(a,b)$, $(b,c)$, and $(c,a)$. Summing counts each reciprocal on the left twice and gives $4\sum_{\mathrm{cyc}}1/(a+b)$ on the right. Dividing by 2 gives exactly the reduced inequality. Equality requires equality in all three pairwise bounds, which occurs when $a=b=c$.
\end{tcolorbox}

\begin{tcolorbox}[proof trace panel, breakable, title={Final response},
    title after break={Final response (continued)},
    colframe=ProofAnswerGreen, colbacktitle=ProofAnswerGreen, colback=ProofAnswerGreen!9]
\textbf{Reduce the original inequality.}
Since $2(a+b+c)>0$, we may multiply both sides by that quantity. Using $(a+b+c)ab/(a+b)=ab+abc/(a+b)$ for each of the three cyclic terms, we obtain
\[
2(a+b+c)\sum_{\mathrm{cyc}}\frac{ab}{a+b}
=2(ab+bc+ca)+2abc\left(\frac{1}{a+b}+\frac{1}{b+c}+\frac{1}{c+a}\right).
\]
The new right-hand side is $3(ab+bc+ca)$. Cancelling $2(ab+bc+ca)$ and dividing by $2abc>0$ therefore reduces the claim to
\[
\frac{1}{a+b}+\frac{1}{b+c}+\frac{1}{c+a}
\leq \frac{ab+bc+ca}{2abc}
=\frac{1}{2}\left(\frac{1}{a}+\frac{1}{b}+\frac{1}{c}\right).
\]

\textbf{Prove the reciprocal inequality.}
For every pair of positive numbers $x,y$,
\[
\frac{1}{x}+\frac{1}{y}-\frac{4}{x+y}
=\frac{(x+y)^2-4xy}{xy(x+y)}
=\frac{(x-y)^2}{xy(x+y)}\geq 0.
\]
Apply the pairwise inequality to $(a,b)$, $(b,c)$, and $(c,a)$. Adding gives
\[
2\left(\frac{1}{a}+\frac{1}{b}+\frac{1}{c}\right)
\geq 4\left(\frac{1}{a+b}+\frac{1}{b+c}+\frac{1}{c+a}\right).
\]
Division by 4 proves the reduced inequality. The preceding transformations are reversible, establishing the original inequality. Equality occurs precisely when the three pairwise squares vanish, or equivalently when $a=b=c$.\hfill$\square$
\end{tcolorbox}
\endgroup

\Needspace{9\baselineskip}
\subsection{Domain-Specific RL}
\label{app:case-domain-rl}

\begingroup
\definecolor{RLCaseFrame}{HTML}{475460}
\definecolor{RLReferenceGreen}{HTML}{467566}
\tcbset{domain question/.style={
    enhanced, boxrule=0.6pt, arc=3pt,
    colframe=RLCaseFrame, colback=black!3, colbacktitle=RLCaseFrame,
    coltitle=white, fonttitle=\bfseries, fontupper=\small,
    left=8pt, right=8pt, top=4pt, bottom=4pt,
    toptitle=3pt, bottomtitle=3pt,
    before skip=6pt, after skip=4pt,
}, domain reference/.style={
    enhanced, boxrule=0.4pt, arc=2pt,
    colframe=RLReferenceGreen, colback=RLReferenceGreen!9,
    colbacktitle=RLReferenceGreen, coltitle=white, fonttitle=\bfseries,
    left=6pt, right=6pt, top=3pt, bottom=3pt,
    toptitle=2pt, bottomtitle=2pt, before skip=4pt, after skip=0pt,
}}

\begin{tcolorbox}[domain question, title={Physics RL: Small vertical oscillations}]
\textbf{Problem.} An elevator of mass $M$ hangs from a rope of negligible mass. The tension is $F(l)=\beta l^2$, where $l$ is the extension from the rope's natural length and $\beta>0$. Find the period of small vertical oscillations about equilibrium.
\begin{tcolorbox}[domain reference, title={Reference answer}]
At the equilibrium extension $l_0$, $\beta l_0^2=Mg$. A small displacement $u$ changes the tension by $\beta(l_0+u)^2-\beta l_0^2=2\beta l_0u+\beta u^2$. Keeping terms linear in $u$ yields $M\ddot u=-2\beta l_0u$ and hence the period $T=2\pi\sqrt{M/(2\beta l_0)}$.
\end{tcolorbox}
\end{tcolorbox}

\begin{tcolorbox}[domain question, title={Chem \& Bio RL: Molecular orbital symmetry}]
\textbf{Problem.} Place $\mathrm{H_2O}$ in the $yz$ plane with the $z$ axis along the $C_2$ axis. Classify the hydrogen $1s$ combinations $\phi_1=\psi_{A1s}+\psi_{B1s}$ and $\phi_2=\psi_{A1s}-\psi_{B1s}$ under $C_{2v}$. Which oxygen orbitals ($2s$, $2p_x$, $2p_y$, $2p_z$) can mix with each?
\begin{tcolorbox}[domain reference, title={Reference answer}]
The symmetric combination $\phi_1$ has $A_1$ symmetry and mixes with oxygen $2s$ and $2p_z$. The antisymmetric combination $\phi_2$ transforms as $y$, has $B_2$ symmetry, and mixes with $2p_y$. Neither combination matches the $B_1$ symmetry of $2p_x$.
\end{tcolorbox}
\end{tcolorbox}

\begin{tcolorbox}[domain question, title={Chem \& Bio RL: Atmospheric oxygen isotopes}]
\textbf{Problem.} How do photosynthesis and respiration affect the isotopic composition of atmospheric oxygen? Explain the Dole effect and distinguish mass-dependent from mass-independent fractionation.
\begin{tcolorbox}[domain reference, title={Reference answer}]
Photosynthesis supplies oxygen derived from water, and respiration preferentially consumes oxygen containing \({}^{16}\mathrm{O}\). The residual oxygen is enriched in \({}^{18}\mathrm{O}\), contributing to the Dole effect. This biological fractionation follows isotope mass. Stratospheric photochemistry introduces a mass-independent \({}^{17}\mathrm{O}\) anomaly, with atmospheric oxygen depleted in \({}^{17}\mathrm{O}\) relative to the mass-dependent relation.
\end{tcolorbox}
\end{tcolorbox}

\begin{tcolorbox}[domain question, title={Scientific Coding RL: Mesh segmentation validation}]
\textbf{Problem.} Implement a mesh segmentation and validation pipeline in four successive subproblems.
\begin{enumerate}[leftmargin=1.7em,itemsep=1pt,topsep=2pt]
    \item Build the unit-weight vertex adjacency $A$ from triangular faces and return $L=D-A$.
    \item Compute the ratio of the largest eigenvalue of $L$ to its smallest nonzero eigenvalue.
    \item Use the Fiedler vector of $L$ to label vertices 1 for positive entries and 0 otherwise.
    \item Compare with reference labels using the Rand index and variation of information computed from scratch.
\end{enumerate}
\begin{tcolorbox}[domain reference, title={Reference approach}]
Construct a symmetric unit-weight adjacency matrix and set $D_{ii}=\sum_j A_{ij}$. Sort the eigenvalues of $L=D-A$ and divide the largest by the smallest nonzero eigenvalue. Threshold the Fiedler vector, corresponding to the second-smallest eigenvalue, at zero. Compute the Rand index as the fraction of vertex pairs on which the two partitions agree. Compute variation of information from their contingency matrix as $H(C)+H(C^\star)-2I(C;C^\star)$ for the predicted partition $C$ and reference partition $C^\star$. The training record evaluates implementations with executable tests.
\end{tcolorbox}
\end{tcolorbox}
\endgroup

\endgroup

\end{document}